\ifdefined\pdfminorversion\pdfminorversion=7\fi
\documentclass[10pt,letterpaper]{article}
\usepackage[letterpaper,top=0.82in,bottom=0.82in,left=.74in,right=.74in,headheight=13pt,headsep=15pt,footskip=29pt]{geometry}
\usepackage{times,amsmath,amssymb,graphicx,color,array,fancyhdr,multicol}
\DeclareMathSizes{11}{11}{8}{6}
\usepackage[numbers,sort&compress]{natbib}
\usepackage[bookmarksopen=false,colorlinks=true]{hyperref}
\definecolor{ink}{rgb}{.064,.157,.233}
\definecolor{blue}{rgb}{.028,.284,.50}
\definecolor{slate}{rgb}{.235,.31,.38}

\newcommand*{\authorunit}[1]{\textsuperscript{#1}}
\newcommand*{\authorrow}{\\[.16em]}
\newcommand*{\authornames}{%
  Hao Zhang\authorunit{1}, Yuping Yan\authorunit{1}, Yitian Hong\authorunit{2}, Luying Feng\authorunit{1},\authorrow
  Tianhong Wang\authorunit{1}, Fengqi Dai\authorunit{1}, Wei Chen\authorunit{1}, Yaochu Jin\authorunit{1}%
}
\newcommand*{\affiliations}{%
  \authorunit{1}\,Westlake University, Hangzhou, China\\
  \authorunit{2}\,East China University of Science and Technology, Shanghai, China%
}
\newcommand{\printauthors}{%
  \vspace{.65em}{\large\bfseries\authornames\par}%
  \vspace{.40em}{\normalsize\affiliations\par}}

\newcommand{\papertitle}{When the Ground Gives Way: Closed-Loop Foothold Planning with Predicted Foot Placement and Contact-Guided Recovery}
\hypersetup{pdftitle={\papertitle},pdfauthor={\authornames},pdfsubject={Legged locomotion, support failure and recovery in simulation},pdfkeywords={quadruped locomotion, foothold planning, support transfer, contact memory},linkcolor=blue,citecolor=blue,urlcolor=blue}
\newcommand{\projectlink}{\href{https://capability-aware.github.io/when-the-ground-gives-way/}{\textsf{Project page, videos and comparison tables}}}
\makeatletter
\renewcommand\section{\@startsection{section}{1}{\z@}{-2.3ex plus -.2ex minus -.2ex}{.9ex}{\large\bfseries\color{ink}\raggedright}}
\renewcommand\subsection{\@startsection{subsection}{2}{\z@}{-1.85ex plus -.2ex minus -.2ex}{.65ex}{\normalsize\bfseries\color{ink}\raggedright}}
\long\def\@makecaption#1#2{\vskip\abovecaptionskip{\small\noindent\textbf{\color{blue}#1.}\enspace #2\par}\vskip\belowcaptionskip}
\makeatother
\newcommand{\fig}[1]{Fig.~\ref{#1}}
\newcommand{\tab}[1]{Table~\ref{#1}}
\newcommand{\ap}[1]{\hyperref[sec:#1]{Appendix~#1}}

\newcommand{\topic}[1]{\par\smallskip\noindent\textbf{#1.}\enspace}
\newcommand{\tbl}{\centering\small\setlength{\tabcolsep}{2.1pt}\renewcommand{\arraystretch}{1.13}}

\begin{document}
\pdfbookmark[0]{When the Ground Gives Way}{paper}
\twocolumn[{\centering
{\color{ink}\fontsize{20.3}{23.4}\selectfont\bfseries When the Ground Gives Way\par}
\vspace{.22em}
{\color{ink}\fontsize{15.1}{17.6}\selectfont\bfseries Closed-Loop Foothold Planning with Predicted Foot Placement\\and Contact-Guided Recovery\par}
\printauthors
\vspace{.50em}{\small\projectlink\par}\vspace{1.0em}
}]
\thispagestyle{plain}
\noindent{\small\textbf{Abstract.}\enspace%
% BEGIN ABSTRACT
A foothold that appears stable may sink or slide only when a legged robot transfers weight onto it. The robot may remain upright yet be unable to take another step. How can it withdraw the affected foot, restore support, and continue toward its original goal? We present a closed-loop foothold planner that uses the same fixed foothold-tracking controller for forward steps and recovery. The planner combines terrain geometry from depth images with recent motion and contact history. For each candidate step, it predicts foot placement, body motion, and the likelihood of landing near the target and sustaining load there. It uses these predictions to select a leg and a foothold while checking whether another leg can follow. Even after touchdown, the planner can revise its choice of foothold. If contact feedback indicates that the ground is giving way, it interrupts the step and plans a return to a reachable site where the same foot previously bore weight. It verifies stable support before resuming forward planning. We evaluated the planner on a simulated quadruped across three mixed-terrain layouts combining uneven stairs, transitions between single and paired beams, and irregularly spaced stepping stones. With mid-step recovery enabled, the robot regained support and completed a step with another leg after each of eight withdrawals. It reached its goal on all six routes with yielding footholds, compared with only one of six when recovery was delayed until the step ended.
% END ABSTRACT
\par}

\section{Introduction}
Foothold planning and control enable legged robots to place their feet accurately on irregular stairs, narrow beams, and stepping stones~\citep{kim,montenegro,start}. The choice of foothold also shapes the next step. A robot may reach either of two stones with a front foot, yet stepping onto the farther one can leave a rear leg too extended to follow. Terrain-aware planners account for this dependence by optimizing footholds and body motion together~\citep{tamols,grandia}. Even when the planned motion is feasible, the stone may begin to sink or slide as the robot shifts its weight onto it.

Predicting how a robot will respond to a command~\citep{taouil} can guide both planning and policy training. The perceptive forward dynamics model (FDM) predicts motion and failure risk for candidate velocity commands~\citep{roth}, while Terrain-Grounded Imagination (TGI) trains locomotion policies using learned dynamics and terrain geometry in imagined rollouts~\citep{tgi}. Robust Open-world Autonomous Mobility (ROAM) uses vision-language reasoning to identify hazards that geometry alone may miss~\citep{miki2026roam}. Yet two stones can look identical until one begins to sink under load. How can the robot revise its choice of foothold once it has begun to rely on that foot for support?

\begin{figure}[!b]
\centering
% Paired simulations at Nav3 B2 H1. First load defines time zero.
\includegraphics[width=\columnwidth]{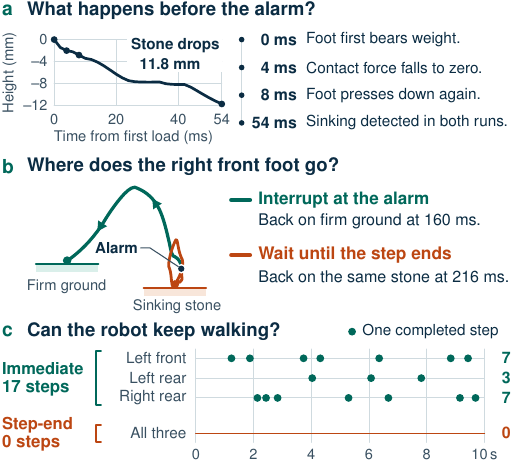}
\caption{\textbf{Same alarm, different outcomes.} (a) Time and stone height are measured relative to the first load on the stone. (b) The paths trace the right front foot from the alarm at 54\,ms to 240\,ms. At the end of this interval, the foot bears weight on firm ground with Immediate and on the sinking stone with Step-end. (c) Each dot marks a step completed by another leg with sustained load near its target. Consecutive steps by the same leg count separately. \ap{R} gives the withdrawal timeline.}
\label{fig:lead}
\end{figure}

The first decision is \emph{when to interrupt the step}. Tracking control can help a robot stay upright on deformable ground~\citep{dtc}. A commanded step continues after touchdown as the controller transfers weight onto the foot. In both runs in \fig{fig:lead}, the right front foot briefly unloads 4\,ms after first bearing weight and presses down again at 8\,ms. The planner detects the sinking stone at 54\,ms. We vary only when it responds. It either interrupts the step at the alarm (\emph{Immediate}) or waits for the controller to finish the step (\emph{Step-end}). With Immediate, the foot returns to firm ground and the other three legs complete 17 steps in the first ten seconds after loading begins. With Step-end, the foot lands back on the sinking stone. The robot stays upright for the same ten seconds, yet no other leg completes a step.

% Keep the return-site question with its explanation.
\par\ifdim\pagetotal>\dimexpr\pagegoal-4\baselineskip\relax\newpage\fi
\noindent The second decision is \emph{where to return the foot}. In the probing strategy of Medeiros et al.~\citep{medeiros}, the foot returns to its previous support if nearby alternatives prove unsafe. The robot then waits for a new direction of travel. During forward walking, the previous foothold may already be out of view or beyond reach. The body and the other feet may also have moved. Returning one foot to its previous position does not necessarily restore the previous stance. We therefore test whether withdrawal enables a \emph{support transfer}, in which another leg completes a step and sustains load near its target.

We plan a withdrawal as a new step from the robot's current stance (\fig{fig:planner}). For forward walking, the planner uses depth images to find footholds for several legs. For a withdrawal, it searches the affected foot's \emph{contact memory} for sites where that foot previously bore weight. In both cases, it predicts foot placement and body motion under the same fixed controller to assess whether another leg can follow. After a withdrawal, the planner verifies stable support before resuming navigation. By consulting each foot's memory in turn, the robot can also walk backward across footholds that are now out of view.

\par\smallskip
\begingroup
\samepage
\noindent\textbf{\color{ink}Contributions}\par\nobreak
\begin{list}{\textbullet}{%
  \setlength{\leftmargin}{1.12em}\setlength{\labelwidth}{.75em}%
  \setlength{\labelsep}{.37em}\setlength{\topsep}{.28em}%
  \setlength{\partopsep}{0pt}\setlength{\parsep}{0pt}\setlength{\itemsep}{.32em}}
\item \textbf{Predictive planning beyond touchdown.} Our planner uses depth images and proprioception to predict foot placement and body motion for each candidate step. It selects a leg and a foothold together, then uses contact feedback to interrupt the step and revise the target if support fails under load. The same fixed controller executes forward steps and withdrawals.

\item \textbf{Per-foot memory for withdrawal and retreat.} We rank each foot's past supports by predicted landing quality, travel distance, and the reach of the other legs. On three backward crossings of nearly 3\,m each, the robot used records over 30\,s old to return to footholds it could no longer see.

\item \hyphenpenalty=10000\relax \textbf{Recovery beyond balance.} We use \emph{support transfer} to test whether a robot that stays upright can take another step. In paired simulations, mid-step recovery enabled transfer in 8/8 cases, compared with 1/8 when the planner waited for the step to end. Without retraining or retuning, the same planner completed all six routes under both firm and yielding conditions. With delayed recovery on yielding ground, it finished only the route on which no foothold failed.
\end{list}
\endgroup

\par\ifdim\pagetotal>\dimexpr\pagegoal-7\baselineskip\relax\newpage\fi
\section{Related work}
% Avoid a one-letter end fragment when a local TeX format lacks English defaults.
\lefthyphenmin=2\relax\righthyphenmin=3\relax
\subsection{Assessing footholds before loading}
An elevation map helps identify potential footholds~\citep{belter}. Which sites a leg can reach depends on how the body moves. Planners account for this coupling by optimizing footholds and body motion together~\citep{tamols,grandia} or combining learned footstep selection with trajectory planning~\citep{deepgait,rloc}. Perceptive policies adapt gait to terrain~\citep{miki,parkour}. TempoLoco uses proprioception to combine depth observations across time scales as the robot moves~\citep{zhang2026beyond}.

A robot can anticipate hazards that geometry misses by interpreting visual cues~\citep{miki2026roam} or by learning from past contacts on similar surfaces. Terrain-aware contact supervision (TACOS)~\citep{tacos} uses instability measured during stance to train a visual predictor of foothold risk. These approaches help assess a foothold before the robot transfers weight onto it. Our planner also uses contact feedback to revise the very step that produced it, while the foot is still taking weight.

% Queue the two-column overview for the page that introduces the method.
\begin{figure*}[t]
\centering
\includegraphics[width=\textwidth]{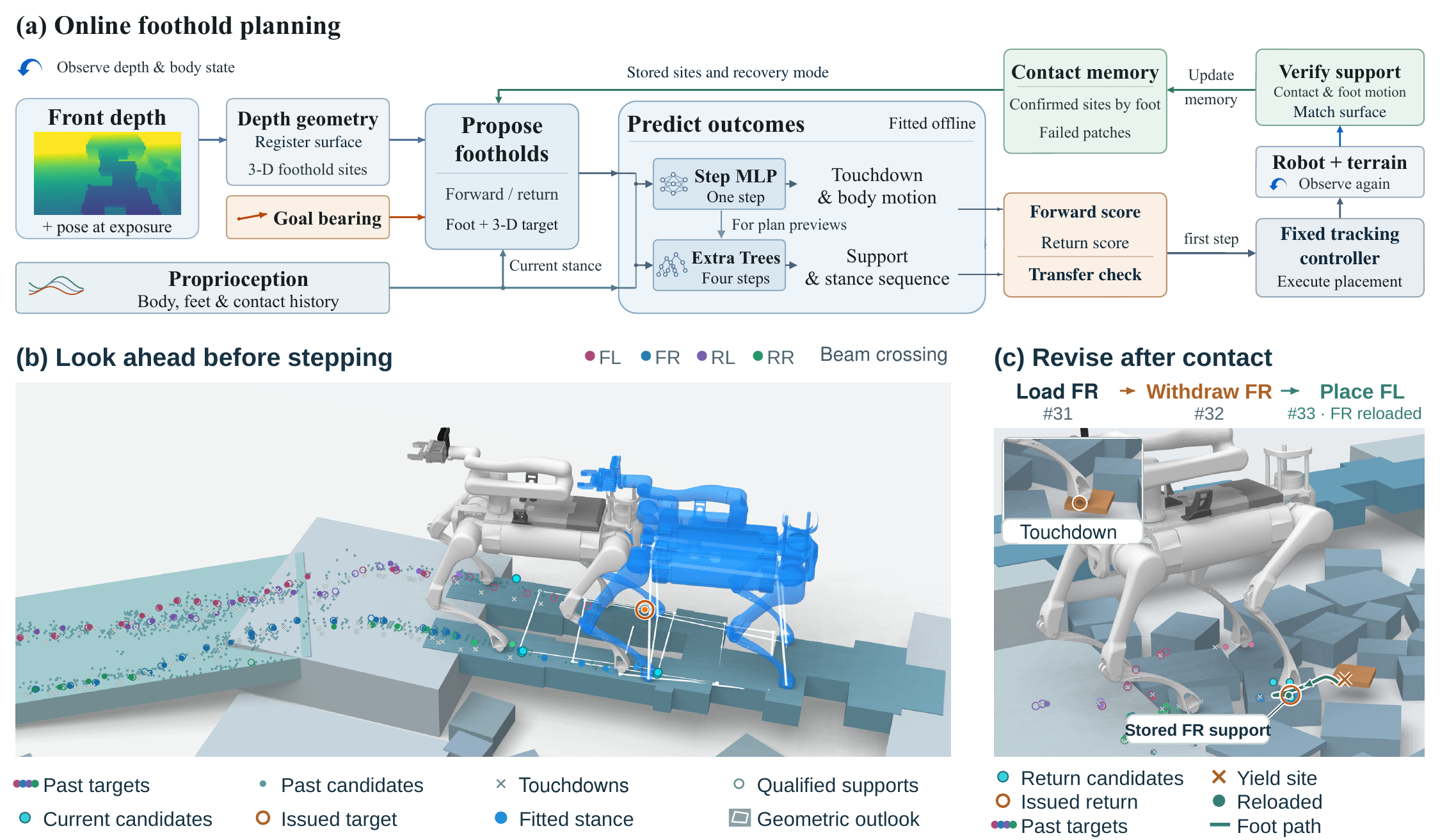}
\caption{\textbf{Choosing a foothold and revising it after touchdown.} (a) The planner combines one-step predictions with terrain geometry to rank forward steps. Longer previews help check whether another leg can follow. The controller executes only the first step of each plan. (b) The blue robot shows the predicted stance at the end of a candidate sequence. (c) When a stone sinks, the right front foot (FR) returns to a site that previously supported it. Once support is verified, the left front foot (FL) steps. Command numbers refer to earlier runs.}
\label{fig:planner}
\end{figure*}

\par\ifdim\pagetotal>\dimexpr\pagegoal-9\baselineskip\relax\newpage\fi
\subsection{Predicting the consequences of a command}
Learned models can guide both policy training and online planning by predicting how a robot will respond to its commands. During policy training, TGI~\citep{tgi} uses predicted foot locations to select the terrain patches a policy observes in imagined rollouts. For navigation with velocity commands, learned models can predict the resulting footsteps and body motion~\citep{taouil} or estimate the risk of failure along a candidate trajectory~\citep{roth}.

When a planner specifies foot targets directly, learned models can screen contact transitions and adjust targets to compensate for tracking errors~\citep{akizhanov}. Under a fixed foothold-tracking controller, we predict foot placement, body motion, and the likelihood of landing near the target and sustaining load there. We use these predictions to rank candidate footholds for both forward steps and withdrawals, penalizing choices that would leave another leg too extended to advance.

\subsection{Contact feedback and recovery}
Proprioceptive feedback helps robots adapt to changing terrain~\citep{lee,rma} and track footholds on deformable ground~\citep{dtc}. Kadokawa et al.~\citep{kadokawa2026retreat} train a wheeled quadruped to retreat to firm ground after a collapse. Robots can also test a surface by applying force with a foot~\citep{ambe} or a probing arm~\citep{haddeler}. If a probe triggers a collapse, the foot can return to its previous support before the next attempt~\citep{tennakoon2020probe} or after nearby alternatives prove unsafe~\citep{medeiros}.

Our planner monitors support during weight transfer without a separate probing maneuver. During forward travel, rear feet can reuse sites the front feet occupied~\citep{kim} or tested~\citep{tennakoon2020probe}. For withdrawal, we draw on sites where the \emph{same} foot previously bore weight. After a mid-step interruption, the planner retrieves these sites from per-foot contact memory and ranks them from the current stance. It seeks a stance that permits support transfer and continued progress toward the original goal. By consulting each foot's memory in turn, the robot can also retrace its path across footholds now out of view.

\section{Closed-loop foothold planning}\label{sec:method}

\begingroup
\setlength{\abovedisplayskip}{4pt plus 1pt minus 1pt}
\setlength{\belowdisplayskip}{4pt plus 1pt minus 1pt}
\setlength{\belowdisplayshortskip}{4pt plus 1pt minus 1pt}
\subsection{Planning interface and candidate generation}\label{sec:method-interface}
A front foot may reach either of two stones equally well. Stepping onto the farther one can draw the body forward until a rear leg approaches its reach limit. We therefore evaluate each step by where the foot is likely to land and by the stance it leaves for the next leg.

The planner in \fig{fig:planner}(a) predicts foot placement, support, and body motion for each candidate step (Sections~\ref{sec:method-prediction}--\ref{sec:method-ranking}). During loading, it can use contact feedback to interrupt the step and select a return site from the affected foot's memory (Sections~\ref{sec:method-failure}--\ref{sec:method-recovery}). The same fixed foothold-tracking controller regulates balance and executes one command at a time.

A command $(i,p)$ pairs leg $i$ with a 3D target $p$ in the local odometry frame. With eligible legs $\mathcal I_t$ and targets $\mathcal P_t(i)$ for each leg, the action set is
\begin{equation}
 \mathcal A_t=\{(i,p)\mid i\in\mathcal I_t,\ p\in\mathcal P_t(i)\}.
 \label{eq:interface}
\end{equation}
To advance toward goal $g$, we back-project depth images using the camera pose at exposure and identify patches on the local map $\mathcal M_t$ large enough for a foot. The choice of leg determines which three feet will support the body.

For withdrawal, we set $\mathcal I_t=\{i\}$ for the affected leg $i$ and query per-foot contact memory $\mathcal C_t$ for sites that supported that foot. During retreat, each leg can reuse its own footholds from the outward path even after they leave the camera's view. In all cases, we check reach, clearance from other feet, and distance from known failures.

\subsection{Prediction of landing quality and body motion}\label{sec:method-prediction}
A neural network with 24 hidden units predicts how the controller will execute each candidate step. It combines the command and local geometry with the estimated body and foot state $x_t$ and recent motion and contact history $\mathcal H_t$.

\topic{Landing quality}
We define \emph{touchdown} as the first rise in load above 1\,N after unloading. The distance from the sole to $p$ at touchdown is the \emph{first-touch error}. A \emph{qualified landing} ($Q=1$) requires command completion, touchdown on a valid surface within 32\,mm of $p$, and at least 10\,N of load within that radius for three consecutive samples at 50\,Hz.

Landing just outside this radius and missing the stone entirely both yield $Q=0$. To distinguish these outcomes, we combine the predicted probabilities of qualification $\hat q$ and touchdown $\hat t$ with the predicted first-touch error $\hat e$ in meters. The landing utility is
\begin{equation}
 \hat u=\hat q+0.25\hat t+
 0.50\hat t\left(1-[\hat e/0.10]_0^1\right).
 \label{eq:utility}
\end{equation}
Brackets clip a value to the indicated interval.

\topic{Body motion}
To estimate how far the supporting legs will stretch, we predict body translation over the first 0.20\,s after the command is issued, along with roll and pitch at that time. This horizon can include the start of the next step.

\topic{Learning to compare footholds}
We train on 470 pairs of targets for the same leg from matched states and validate on 86 pairs. The loss combines prediction errors with a ranking term weighted by the absolute difference in measured landing utility (\ap{B}).

\subsection{Forward step ranking and feasibility checks}\label{sec:method-ranking}
As in training, we compare targets for the same leg. The relative utility
$\Delta\hat u_{i,p}=\hat u_{i,p}-\max_{p'\in\mathcal P_t(i)}\hat u_{i,p'}$
is zero at each leg's best target. Other terms break this tie across legs.

\topic{Forward ranking}
For leg $i$, let $h_i$ be progress from the initial stance and $n_i$ its command count. The terms $\Delta h_i=h_i-\min_k h_k$ and $\Delta n_i=n_i-\min_k n_k$ favor legs that have advanced less or moved less often. The signed margin $m_i$ is positive when the body projects inside the triangle of the other feet. The forward score is
\begin{equation}
\begin{aligned}
 S_1(i,p)={}&\Delta\hat u_{i,p}-w_C C(i,p)-w_e e_{\rm ext}(i,p)\\
 &-w_h\Delta h_i-w_n\Delta n_i+w_m[m_i]_{-0.08}^{0.08}.
\end{aligned}
\label{eq:one}
\end{equation}
The geometric cost $C$ penalizes deviations in stride, lateral placement, and height, with additional penalties for poor surface coverage or spacing (\ap{D}).

To compute $e_{\rm ext}$, we hold the supporting feet fixed and translate the body by the predicted displacement. After subtracting each leg's nominal fore--aft offset, we penalize the largest absolute deviation beyond 0.245\,m. With distances in meters, the weights $(w_C,w_e,w_h,w_n,w_m)=(20,4,4,0.3,2)$ stay fixed across all layouts and support conditions in full navigation.

\topic{Checking the next step}
Near an edge, a trailing leg may have room to swing but nowhere to land. We check for a reachable foothold. A tree ensemble trained offline predicts body and foot motion and support over four steps (\ap{C}). In full navigation, a separate check can revise the choice if these forecasts indicate small support margins, poor landing accuracy, or difficulty returning to a stored site. Only the short forward test in Section~\ref{sec:forward} can add a four-step score to $S_1$.

Short local physics simulations with a copy of the controller on surfaces reconstructed from depth can reject or reorder candidates. A \emph{joint guard} blocks a command if any initial joint target differs from the last applied target by more than 0.55\,rad.

\subsection{Support failure detection under load}\label{sec:method-failure}
A foot can still carry substantial load as the ground beneath it sinks. At the alarm in \fig{fig:lead}, the right front foot had descended 6.8\,mm relative to the other supporting feet and still bore an estimated 58\,N.

To separate local sinking from motion shared by several feet, let $z_i(t)$ be the height of the estimated sole position $f_i(t)$ in the local odometry frame. For times $s<t$, we subtract the median descent of the other feet $P$ supporting the body at both times,
\begin{equation}
 D_i(s,t)=z_i(s)-z_i(t)-
 \operatorname*{median}_{k\in P}\!\big(z_k(s)-z_k(t)\big).
 \label{eq:descent}
\end{equation}

Positive $D_i$ indicates excess descent. We estimate vertical load from joint and inertial measurements without access to true contact forces, surface identities, or panel displacements.

The test requires at least 20\,N of estimated load and a horizontal distance below 32\,mm from target $p$. If the sole lies more than 10\,mm below the mapped surface and $D_i(s,t)>4$\,mm for $t-s\in[20,120]$\,ms, the planner can interrupt the step. \ap{E} gives reliability checks and additional alarms for early motion and loss of support.

\subsection{Per-foot contact memory and recovery planning}\label{sec:method-recovery}
As the body moves, the last foothold can fall out of reach. We therefore retain several sites per foot and rank them from the current stance when support fails.

\topic{Per-foot contact memory}
Over a window $W$ of at least 0.20\,s of continuous confirmed support, we store the median position of foot $i$ if
\begin{equation}
 \left\|\max_{\tau\in W} f_i(\tau)-
 \min_{\tau\in W} f_i(\tau)\right\|_2\leq12\,\mathrm{mm}.
 \label{eq:store}
\end{equation}
We take medians and extrema along each axis. If the median is less than 25\,mm from the latest site stored for that foot, we update only that site's timestamp.

\topic{Choosing a return site}
We exclude targets within 130\,mm of the failure and recheck reach and clearance. For a fixed leg and stance, the utility reference, progress, command count, and support margin in Eq.~\eqref{eq:one} are constant across targets. Replacing $C$ with squared horizontal travel and dropping these constants yields an equivalent initial ranking,
\begin{equation}
 S_{\rm ret}(i,p)=\hat u_{i,p}
 -w_C\|p_{xy}-f_{i,xy}(t)\|_2^2
 -w_e e_{\rm ext}(i,p).
 \label{eq:return}
\end{equation}
A farther site can offer a better landing or leave the other legs less extended. Execution checks take precedence. If no direct return is admissible, the foot can take an intermediate step on connected terrain.

\topic{Redirecting the foot during the step}
The planner can revise the active target so the same controller lifts the foot clear of the failing surface and guides it toward the stored site. The foot may already bear weight there when the planner issues a separate return command (\ap{R}).

\topic{Resuming forward planning}
For 0.20\,s, all four feet must maintain confirmed contact. The returning foot must stay within 30\,mm of the stored site in three dimensions and satisfy Eq.~\eqref{eq:store}. Any failed check, including those on body tilt, angular speed, and localization continuity, restarts the interval (\ap{E}).

Forward planning then resumes toward the original goal. The planner may still adjust the same foot. A support transfer occurs only when another leg completes a step and sustains load near its target.\par
\endgroup

\begin{figure*}[t]
\centering
\includegraphics[width=\textwidth]{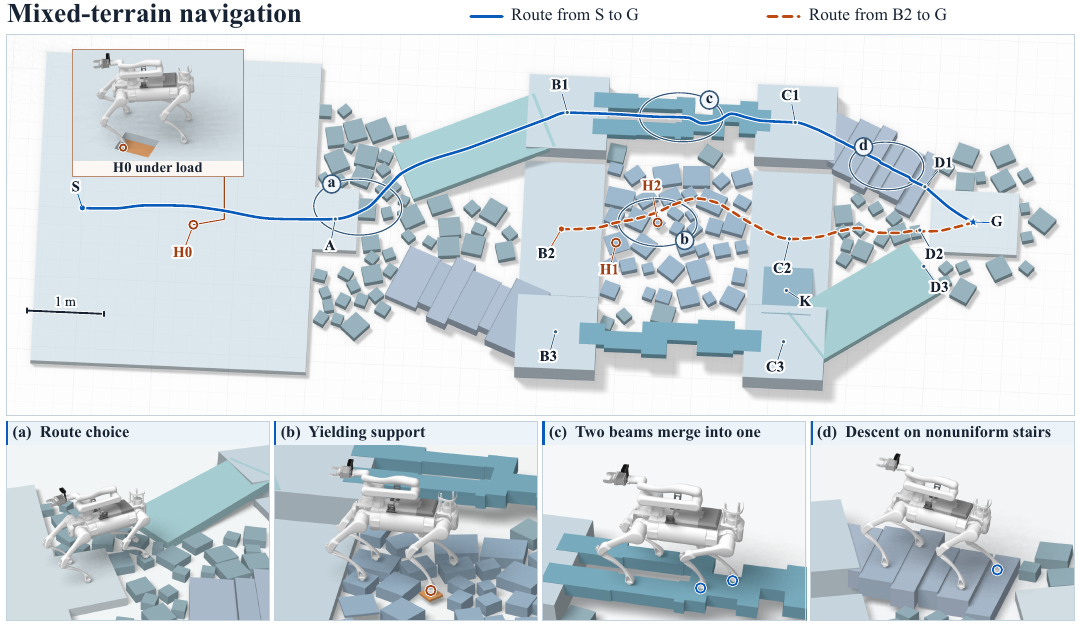}
\caption{\textbf{Two ways to approach the same goal on Nav3.} (a) The approach from S leads to a fork. (b) From B2 the robot faces stepping stones. (c,d) The upper route includes a transition from two beams to one and a descent on uneven stairs. H0--H2 mark panels whose response we can change. The planner receives neither the illustrated routes nor the panel identities. \fig{fig:paths} shows measured paths.}
\label{fig:course}
\end{figure*}

\par\ifdim\pagetotal>\dimexpr\textheight-6\baselineskip\relax\newpage\fi
\section{Experimental design}\label{sec:exp}
We test how recovery timing affects the next step and the rest of the route. We also ask which past footholds remain useful and when predictions change the step the robot takes.

\subsection{Simulation platform and mixed terrain}\label{sec:platform}
We simulate a Unitree B2RM with its arm folded in MuJoCo~\citep{mujoco}. Physics runs at 500\,Hz and control at 50\,Hz with a nominal 6\,ms actuation delay. A front camera supplies $96\times54$ depth images at 10\,Hz. Local previews use MuJoCo on surfaces reconstructed from depth. Planning can pause the simulator. We measure events in simulation time and report wall time in Section~\ref{sec:discuss}.

Three mixed-terrain layouts (Nav, Nav2, and Nav3) combine randomly sized, spaced, and oriented stepping stones, transitions between single and paired beams, and stairs with varying riser heights and tread depths (\fig{fig:course}). Each layout offers two routes to G, one from the approach platform S and one from B2 among the stones.

To vary support without changing the approach, we mount selected footholds (H0--H2) on damped vertical slides with 30--96\,mm of travel. In the near-rigid condition, we increase slide inertia at the first loaded simulation step to suppress motion (\ap{N}). The planner receives neither panel labels nor a prescribed route.

\subsection{Evaluation metrics and failure criteria}\label{sec:metrics}
We use simulated contacts to score physical support and commands to identify planner decisions. A foot can regain support before the planner permits another step.

\topic{Recovery}
Stable support requires the withdrawn foot to carry over 1\,N on another valid surface for 0.20\,s with at most 12\,mm of position variation. For support transfer, a different leg must make valid contact, complete a step, and sustain at least 10\,N within 32\,mm of its target for three consecutive 50\,Hz samples. Unlike a qualified landing ($Q=1$, Section~\ref{sec:method-prediction}), transfer allows first contact outside this radius.

\topic{Arrival and termination}
The body must stay within 0.22\,m horizontally of G while each foot exerts over 1\,N on the goal platform for 0.50\,s. Limits of 240\,s from S and 150\,s from B2 include 4.2\,s to stand up. After standing, protective-floor or trunk contact above 1\,N, body height below 0.18\,m, or tilt beyond $60^\circ$ ends a run. Stops due to localization loss, a planted foot leaving its allowed region during a hold, the joint guard, lack of a valid command, or timeout also count as failures. Failure takes precedence over simultaneous arrival (\ap{F}, \ap{G}).

\subsection{Evaluation protocols and comparisons}\label{sec:protocols}
\topic{Intervention timing}
We vary only the response to a contact alarm. \emph{Immediate} allows the planner to interrupt the step at the alarm. \emph{Step-end} waits for the active sequence of joint targets or its safety replacement to finish. Both use the same planner, controller, detector, and safety checks. Sensing and balance control continue throughout.

Five runs yielded eight failures under the right front foot. We replay each event from the original start and delay the response to just that alarm. Both replays of a second failure retain the first mid-step recovery. \emph{Continuation} requires the robot to remain active for 10\,s from first panel load above 1\,N, complete a support transfer, and finish closer to G. We also apply each schedule throughout six routes, including any that bypass the panels. Some events share trajectories, so we report paired counts.

\topic{Contact memory}
We compare sites stored under sustained load (\emph{Load-qualified}), stationary positions regardless of load (\emph{Position only}), and candidates from the current stance and depth alone (\emph{No history}). At H1 we require stable support, subsequent transfer, and 10\,s of operation from the point where trials branch. Separate runs from B2 to G compare ranking past sites with choosing the latest feasible one. In the original retreat tests, all variants share the outward trip from B2 to C2 on each layout. We switch the goal to B2 without a reset and require arrival without deviating more than $30^\circ$ from the initial heading. The retreat planner varies across layouts (\ap{U}).

\topic{Step selection}
To trace how rankings affect execution, we revisit twelve states used to refine the selector, four each on stones, approaches, and descents. Passing requires five qualified commands from the start and 5\,s of operation. \emph{Predicted} uses learned scores. \emph{Geometric} omits them but retains physical previews and the joint guard. For \emph{Reduced state}, we retrain the one-step and four-step predictors without explicit proprioceptive inputs. Our TACOS adaptation shares the controller but uses RGB, its own candidates, and its own leg order. All four methods share a one-time shift of the controller frame at each start. The map and stored sites stay fixed. Navigation omits this shift (\ap{Y}).

\topic{Navigation}
We pair the six Immediate runs with near-rigid counterparts without retraining or retuning. On yielding terrain our FDM adaptation uses model predictive path integral control (MPPI) to select velocities for a different controller. We test FDM on six full routes and nine local passages, and TGI only on the passages. From matched states, TGI receives ideal terrain heights and a local goal. The other systems retain G. Passage requires 100 consecutive physics samples within 0.50\,m of the local goal before 120\,s (\ap{P}).

\section{Results}\label{sec:results}
\subsection{Intervention timing and continued walking}\label{sec:timing}
The robot continued walking in all eight Immediate replays and in one Step-end replay (\tab{tab:timing}). In seven pairs the foot briefly unloaded before the two responses diverged.

\begin{table}[t]
\tbl
\caption{\textbf{Two responses to the same alarm.} The first four rows use eight paired events. The last uses six paired routes. The last column counts pairs in which only Immediate succeeded. No pair favored Step-end.}
\label{tab:timing}
\begin{tabular*}{\columnwidth}{@{\extracolsep{\fill}}lrrr@{}}\hline
Outcome & Immediate & Step-end & Immediate only\\\hline
Active at 10\,s & 8/8 & 2/8 & 6\\
Stable support & 8/8 & 1/8 & 7\\
Support transfer & 8/8 & 1/8 & 7\\
Continuation & \textbf{8/8} & \textbf{1/8} & 7\\\hline
Arrival at G & \textbf{6/6} & \textbf{1/6} & 5\\\hline
\end{tabular*}
\end{table}

\topic{What changed after the alarm}
Observations matched through the alarm in each pair. Joint targets first differed at the alarm, 40--106\,ms after loading began. We counted time under load on the panel from just after the alarm to the earlier stop or the 10\,s cutoff. Immediate reduced this time in every pair. On Nav3 at H1 (\fig{fig:lead}), the foot loaded the stone for 8\,ms under Immediate and 9,476\,ms under Step-end over the same 9.946\,s.

\topic{Waiting for step completion}
At H2, localization loss, protective-floor contact, and the joint guard each stopped one Step-end replay before the planner processed the alarm. Three other replays stopped after it responded. Both remaining replays ended closer to G, but only one included a transfer. Requiring stable support before transfer gave the same continuation counts. Counting only the first alarm per run gave 5/5 versus 1/5 (\ap{G}). Both schedules reproduced two near-rigid controls sample for sample over the intervals checked (\ap{H}).

\topic{From one alarm to a full route}
Immediate reached G on all six routes. Step-end completed only the route that avoided all panels. At H1 on Nav2 from B2, Step-end completed the transfer sooner than Immediate (2.404 versus 4.784\,s), yet the full Step-end run timed out at 150\,s.

\begin{table}[t]
\tbl
\caption{\textbf{Withdrawal and retreat with the original histories.} Distances (m) give the maximum retreat from the switch point with all four feet supporting the robot for at least 40\,ms. The last two rows count successes.}
\label{tab:retreat}
\begin{tabular*}{\columnwidth}{@{\extracolsep{\fill}}lrrrc@{}}\hline
Layout & Load- & Position & No & Contacts$^\ast$\\
 & qualified & only & history & \\\hline
Nav & \textbf{2.956} & 1.582 & 0.641 & 35 (25)\\
Nav2 & \textbf{2.893} & 0.160 & 0.751 & 23 (17)\\
Nav3 & \textbf{2.998} & 1.550 & 0.399 & 24 (21)\\\hline
Short returns & 3/3 & 3/3 & 0/3 & ---\\
Long returns & 3/3 & 0/3 & 0/3 & ---\\\hline
\end{tabular*}
\par\smallskip\raggedright $^\ast$Contacts during successful retreats with the earlier foot position outside the current view. Parentheses count records older than 30\,s.
\end{table}
\begin{figure}[t]
\centering
\includegraphics[width=\columnwidth]{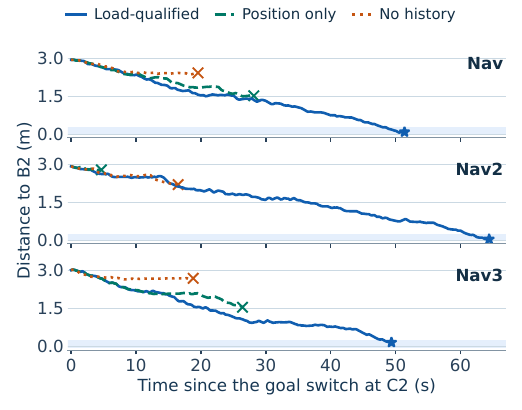}
\caption{\textbf{Retreat without turning.} At time zero the goal changes to B2. Stars mark arrival and crosses mark termination. The shaded band shows the 0.22\,m distance tolerance.}
\label{fig:back}
\end{figure}
\subsection{Contact memory for withdrawal and retreat}\label{sec:history}
Both histories selected the same targets and passed all three short withdrawals. Without history, the robot passed none. The histories differed on longer returns (\tab{tab:retreat}).

\topic{Which past foothold to choose}
From B2, the robot reached G in 3/3 runs when ranking past sites and 2/3 when choosing the latest feasible one. At H2 on Nav2, both choices restored stable support. Only the older site allowed forward planning to resume. In the best 0.20\,s window for each site, the estimated position error peaked at 27.11\,mm for the older site and 33.10\,mm for the newer one, straddling the 30\,mm tolerance (\ap{I}).

\topic{Footholds outside the current view}
With the original Load-qualified histories the robot completed all three retreats, backing up 2.89--3.00\,m (\fig{fig:back}). At 82 contacts the previous foot position was out of view. In 63 cases the record was over 30\,s old. The Position only variant stored more sites on every layout, yet the joint guard stopped all three returns at the left rear leg.

\topic{Stored position and load history}
The original histories differed in both stored coordinates and load requirements. In a separate test, switching from the cluster center to the latest stable position changed all six forward command sequences. For each coordinate rule, we then varied only the load filter. This changed commands in four of six retreat pairs and none of six forward pairs. None of the twelve retreats reached B2. With the original retrieval rule and the navigation planner on the outward trip, two outward paths changed and only one of three returns succeeded (\ap{J.1}). The original crossings show that old contacts can guide retreat beyond the camera view. The benefit of load filtering alone remains unresolved.

\begin{table}[t]
\tbl
\caption{\textbf{Step selection from twelve matched states.} Error is the mean first-touch error on the first command (mm). $Q_1$ and $Q_{1:5}$ count starts with one and five qualified landings, respectively. Pass requires all five and 5\,s of operation (Active). The last column also requires two distinct legs.}
\label{tab:steps}
\begin{tabular*}{\columnwidth}{@{\extracolsep{\fill}}lrrrrrr@{}}\hline
Selector & Error & $Q_1$ & $Q_{1:5}$ & Active & Pass & $\geq$2 legs\\\hline
Predicted & 13.68 & 12 & 12 & 12 & 12 & 11\\
Geometric & 14.12 & 12 & 12 & 11 & 11 & 11\\
Reduced state & 14.39 & 12 & 10 & 11 & 10 & 9\\
TACOS adaptation & 15.03 & 11 & 8 & 6 & 5 & 5\\\hline
\end{tabular*}
\end{table}
\subsection{Predictions and executed steps}\label{sec:forward}
Predicted passed 12/12 windows, compared with 10/12 for Reduced state. Requiring at least two legs to move gave 11/12 and 9/12 (\tab{tab:steps}). On 86 validation pairs, including proprioception reduced the Brier score for the predicted probability $\hat q$ of a qualified landing from 0.116 to 0.093. The mean absolute error in predicting the distance from touchdown to the target fell from 10.20 to 8.51\,mm (\ap{M}).

\topic{From ranking to execution}
Predicted and Geometric preferred different first steps at six starts but issued different commands at only one of those six. At two other starts they agreed on the top choice but issued different commands. Physics previews can reject the top choice, so the order of alternatives matters (\ap{K}). Both selectors passed 11/12 when two legs had to move. At the only start where survival differed, both moved only the right rear leg.

Both selectors qualified on all 60 commands with the initial correction. Rescoring the same contacts against the untranslated map gave 26/60 and 24/60, respectively (\ap{Y}).

\topic{Four-step forecasts}
Only the short test can add the tree ensemble's four-step score~\citep{trees} when every eligible first step has a complete plan (\ap{D}). Predicted and Geometric remained active in all nine windows meeting this condition at the start. In navigation, the separate four-step check changed one internal choice in 4,986 commands. Later checks overrode it (\ap{U}).

\topic{Five steps and continued operation} The TACOS adaptation achieved five qualified landings at eight starts, then stopped before 5\,s at three of them. It passed 5/12 windows but made greater median progress than Predicted (0.317 versus 0.192\,m), including travel before a stop (\ap{Q}).

\begin{figure*}[t]
\centering
\includegraphics[width=\textwidth]{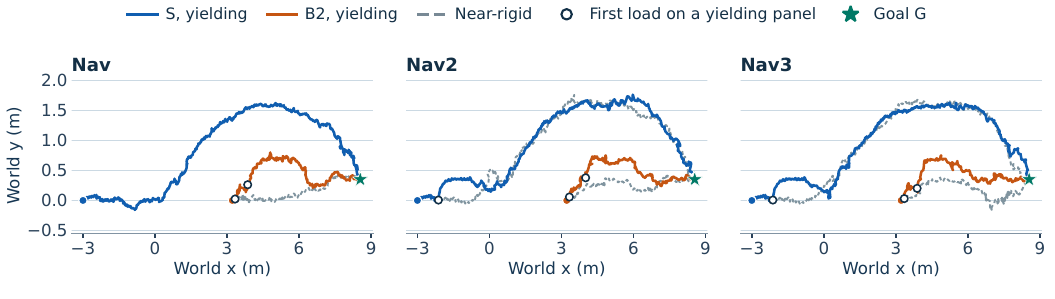}
\caption{\textbf{Body paths from S and B2 to G.} Each panel shows two starts and two support conditions. Circles mark the first load on each yielding foothold. The paths from S on Nav overlap. The axes have different scales.}
\label{fig:paths}
\end{figure*}
\begin{figure*}[t]
\centering
\includegraphics[width=.956\textwidth]{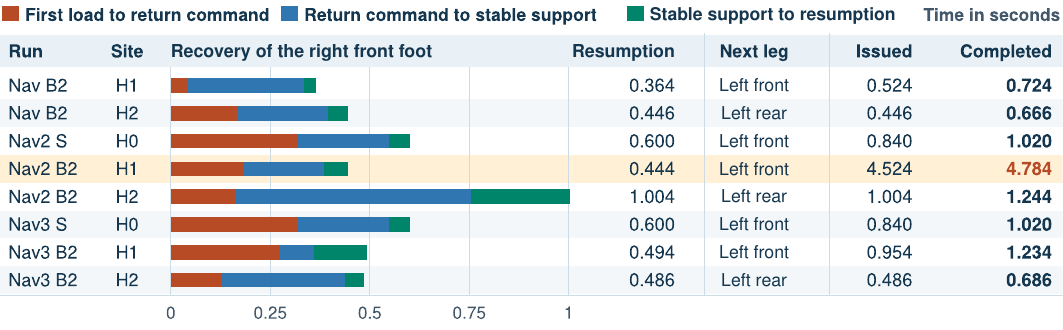}
\caption{\textbf{From first load to support transfer.} Bars end when forward planning resumes. The last two columns show when another leg received and completed its command. In the highlighted event, 4.340\,s elapsed between resumption and transfer (\ap{W}).}
\label{fig:stages}
\end{figure*}
\begin{table}[t]
\tbl
\caption{\textbf{Goal arrival and local passage on yielding terrain.} Each column covers three layouts. Our nine passages come from the six full runs. A dash marks an untested condition.}
\label{tab:nav}
\begin{tabular*}{\columnwidth}{@{\extracolsep{\fill}}lrrrrr@{}}\hline
&\multicolumn{2}{c}{Goal G}&\multicolumn{3}{c}{Local gate (120\,s)}\\
System & S & B2 & B1--C1 & B2--C2 & C1--G \\\hline
Our planner & 3/3 & 3/3 & 3/3 & 3/3 & 3/3\\
FDM + MPPI adaptation & 0/3 & 0/3 & 0/3 & 0/3 & 0/3\\
TGI adaptation & --- & --- & 0/3 & 0/3 & 1/3\\\hline
\end{tabular*}
\end{table}
\subsection{Navigation after support failure}\label{sec:nav}
The same planner reached G on all six routes under both support conditions (\fig{fig:paths}). Five yielding runs produced the eight withdrawals in Section~\ref{sec:timing}. No near-rigid run required withdrawal.

\topic{From renewed support to another step}
All eight withdrawals restored stable support and led to transfer. In three, the robot adjusted the same foot first. Seven transfers finished within 0.740\,s of resuming forward planning. The eighth took 4.340\,s (\fig{fig:stages}). We scored the first four commands after each return. Of these 32 commands, 31 sustained load near the target and 25 qualified (\ap{W}).

\topic{Placement accuracy along the route}
Across six runs from S, the median registration offset between odometry and the simulation frame grew from 10.86\,mm in the first half to 91.22\,mm in the second. With the initial alignment, none of the 1,659 second-half commands met $Q=1$. Realigning targets offline using true body position at command issue reduced median first-touch error over 1,644 touchdowns from 88.73 to 14.27\,mm and yielded 1,531 qualifying commands. We retain the original scores (\ap{Y}).

\topic{Passage and speed}
The FDM adaptation stopped on protective-floor contact in all six runs. Our planner passed all nine local gates, FDM none, and TGI one (\tab{tab:nav}). TGI completed the descent on Nav in 1.97\,s. Our planner took 31.05\,s and passed no gate within 8\,s. These results compare systems with different inputs, commands, and controllers.

\section{Discussion}\label{sec:discuss}
\topic{Recovery beyond balance}
A foot can briefly unload and then press back onto a sinking stone. Mid-step recovery reduced subsequent loading in every pair. The two surviving Step-end replays show why we follow recovery to the goal. In one, the robot stayed upright without a transfer. In the other, it transferred support but later timed out.

\topic{Which sites remain usable}
A stored site can be reachable yet fall inside the exclusion radius. In forward navigation at H1 on Nav, two coordinates for the same site lay 129.9 and 133.6\,mm from the failure. Only the latter cleared the 130\,mm radius (\ap{J.1}). As position estimates drift, locally realigning past contacts before testing clearance could help preserve usable sites.

\topic{Prediction and action}
Holding foot and contact predictions fixed, we varied the body forecast for the first decision. It changed 32 of 627 eligible scores but no issued command in twelve windows (\ap{M.1}). In an earlier planner, using a nominal forecast throughout navigation and recovery reduced arrivals from six to zero despite lower mean translation error (\ap{M}, \ap{V}). To assess a forecast, we must trace how it affects the actions that survive feasibility checks.

\topic{Triggers for recovery}
A body prediction error alone does not identify which foot lost support. In two earlier runs, revising a pending command when body translation error exceeded 38.1\,mm led to joint guard stops. Scheduled replanning reached G in both (\ap{S}). Our planner uses relative foot motion under load to trigger withdrawal and keeps prediction errors for diagnosis.

\topic{Scope of the evidence}
All three layouts informed development. All eight failures involved the right front foot, and the two H0 events shared an approach. One arrival came within 0.04\,mm of the distance limit (\ap{N}). Tests on new layouts and other legs would assess how far these results extend.

\topic{Computation time}
On yielding terrain, updates issuing commands took a median 664\,ms of wall time (95th percentile 4,636\,ms). The eight withdrawal updates took 12.73--796.12\,ms (median 38.81\,ms), excluding preceding updates. Planning can pause simulation, so the 40--106\,ms in Section~\ref{sec:timing} do not establish real-time response. A direct test would run contact monitoring and withdrawal planning independently of forward previews, keep physics running, and measure the delay from alarm to changed joint targets.

\section{Conclusion}\label{sec:conclusion}
Our planner revises footholds after touchdown and can use per-foot memory to retreat across footholds that have passed out of view. In paired simulations, mid-step recovery enabled continued walking after all eight failures and arrival on all six routes. With delayed recovery, the robot continued after one failure and completed only the route that bypassed the yielding footholds.
% References
\onecolumn
\begin{multicols}{2}
\phantomsection\addcontentsline{toc}{section}{References}
\bibliographystyle{plainnat}
\bibliography{references}
\end{multicols}
\clearpage

% Supplementary material
\setlength{\parindent}{0pt}
\setlength{\parskip}{5.25pt}
\renewcommand{\arraystretch}{1.18}
\definecolor{ocean}{rgb}{.028,.284,.50}
\definecolor{grayblue}{rgb}{.22,.306,.36}
\fancyhead[R]{\small\color{slate}Methods and supporting experiments}
\renewcommand{\normalsize}{\fontsize{11}{13.45}\selectfont}
\renewcommand{\small}{\fontsize{9.7}{11.7}\selectfont}
\normalsize
\newcommand{\entry}[2]{\hyperref[sec:#1]{\textbf{#1}\quad #2}\hfill\pageref{sec:#1}\par}
\newcommand{\page}[2]{\clearpage\phantomsection\label{sec:#1}\pdfbookmark[1]{#1. #2}{s#1}\noindent{\color{ocean}\Large\bfseries #1\quad}{\color{ink}\Large\bfseries #2}\par\smallskip}
\newcommand{\head}[1]{\par\medskip{\large\color{ink}\bfseries #1}\par\nopagebreak}
\newcommand{\smallnote}[1]{\par{\small\color{grayblue}#1\par}}
\newcommand{\st}[1]{\par\begingroup\small\setlength{\tabcolsep}{3pt}\begin{tabular*}{\linewidth}{@{\extracolsep{\fill}}#1@{}}\hline}
\newcommand{\en}{\hline\end{tabular*}\par\endgroup}
\newcommand{\fn}[1]{\texttt{\detokenize{#1}}}
\pdfbookmark[0]{Appendices}{onlineappendix}
{\huge\color{ink}\bfseries Methods and supporting experiments\par}
This guide groups Appendices A--Z by topic. For recovery, see G for controlled trials, R for withdrawals and W for subsequent steps. Times are simulated unless marked as wall time.

\begingroup
\setlength{\parskip}{1.15pt}
\head{1\quad How does the planner choose a step?}
\entry{A}{The planning loop and its interfaces}
\entry{B}{Training the single-step predictor}
\entry{C}{Predicting the outcome of four commands}
\entry{D}{Candidate scores and execution checks}

\head{2\quad How are contact and recovery measured?}
\entry{E}{Detecting failure and restoring support}
\entry{F}{Simulation, observations and evaluation criteria}

\head{3\quad When should the planner intervene?}
\entry{G}{Matched responses to eight alarms and six full routes}
\entry{G.1}{Earlier comparison of three responses}
\entry{H}{Near-rigid panels and alternative return sites}
\entry{Z}{Contact timing, recontacts and continued walking}

\head{4\quad Which footholds should the planner remember?}
\entry{I}{Short withdrawals and the choice of a return site}
\entry{J}{Backing from C2 to B2 with stored footholds}
\entry{J.1}{Separating past loading from stored position}

\head{5\quad When do predictions change the walk?}
\entry{K}{From candidate ranking to joint targets}
\entry{L}{First touchdown and the five-second test}
\entry{M}{Forecast accuracy and the role of body motion}
\entry{M.1}{Body forecasts and early command revision}
\entry{V}{Replacing the short-term body forecast}

\head{6\quad Does the robot keep walking and reach the goal?}
\entry{N}{Arrival at the goal under two ground conditions}
\entry{R}{Eight withdrawals during full navigation}
\entry{W}{Return-site selection and support transfer}
\entry{Y}{What does the first-touch error measure?}

\head{7\quad How do other planners compare?}
\entry{O}{Adapting FDM and TGI to the simulated robot}
\entry{P}{Local passage tests from matched starting states}
\entry{Q}{Using TACOS to select a foot and a target}

\head{8\quad Which implementations, timings and traces are comparable?}
\entry{S}{Early replanning from prediction error and computation time}
\entry{T}{Walking faster along previously optimized routes}
\entry{U}{Which results share an implementation?}
\entry{X}{Reading the contact traces and videos}
\endgroup

\page{A}{The planning loop and its interfaces}
The navigation goal stays fixed when the ground gives way. The planner chooses one leg and one target at a time. The same controller handles both forward steps and withdrawals. It uses joint and contact estimates to update joint targets throughout each step, including while the planner waits.

\head{What the planner observes and decides}
\st{lp{0.728\linewidth}}
Symbol & Meaning\\\hline
$x_t$ & Current body state, joint measurements, estimated foot positions and support.\\
$\mathcal H_t$ & Recent body, joint and contact estimates through time $t$.\\
$\mathcal M_t$ & Local surface geometry from depth images and camera poses at capture.\\
$\mathcal C_t$ & Previously loaded sites for each foot and regions to avoid after a failure.\\
$\mathcal I_t,\mathcal P_t(i)$ & Eligible legs and the candidate targets for leg $i$.\\
$\mathcal A_t$ & Candidate leg--target pairs at time $t$.\\
$f_i(t)$ & Estimated sole position in the local odometry frame.\\
$g$ & Destination used to compute the local goal bearing.\\
$a=(i,p)$ & Command to move foot $i$ to a 3-D target $p$ in the local odometry frame.\\
$U=(a_1,\ldots,a_4)$ & A candidate four-step plan. Only its first command can be issued at this decision.\\
\en

\head{Algorithm 1. From observation to the next command}
\st{rp{0.91\linewidth}}
1 & Update the state and contact estimates. Register depth at the camera pose at exposure and match the feet to observed surfaces.\\
2 & Record contacts that meet the storage rule in Appendix E. Check the moving foot for unexpected motion, inconsistent contact or missing support.\\
3 & If the alarm calls for intervention, interrupt the step, mark the failed region and begin recovery for the affected foot.\\
4 & During recovery, check whether forward planning can resume (Appendix E). If the check passes, resume planning toward $g$. Otherwise retrieve reachable sites for that foot and consider intermediate targets if needed.\\
5 & For forward motion, propose footholds and leg orders using the current stance, observed surfaces and goal bearing.\\
6 & Rank forward steps by $S_1(i,p)$ and withdrawal candidates by $S_{\rm ret}(i,p)$. The separate forward test can adjust the first-step ranking with $J_4$ (Appendix D).\\
7 & Check local simulations, the ability of other legs to follow and the joint guard. Issue one admissible command, wait if allowed or report failure.\\
8 & Continue monitoring during execution. An alarm can interrupt the command before it ends.\\
\en

\head{What the ablations retain}
Recent measurements describe how the robot is moving. Contact memory records where it has stood. Exclusions keep the planner from revisiting a failed surface even if it still looks flat. The \emph{No history} variant retains the current stance and exclusions. In \emph{Reduced state}, the controller retains its usual feedback.

\smallnote{The algorithm shows dependencies. One control update may recheck multiple candidates or continue the current command. Some forward checks apply only to specific terrain transitions.}

\page{B}{Training the single-step predictor}
We simulate two targets for the same leg from matched observations and record how the fixed controller responds to each. We group examples by their source terrain so that replicas stay together. Training uses 470 pairs. Validation uses 86 pairs from 12 terrain groups.

\head{Inputs}
Each of twelve samples contains 26 values describing contact probabilities and confirmation flags, the four foot centers relative to the base, and the body's linear and angular velocities. We concatenate the latest sample with the mean of the last four samples minus the mean of the preceding eight. The remaining inputs describe the candidate and its surroundings.

\st{lrp{.57\linewidth}}
Input & Width & Contents\\\hline
History summary & 52 & Current measurements and change between the two windows.\\
Command & 10 & Leg identity, target relative to that foot, observed extent and dwell.\\
Spatial context & 32 & Contact history, visible clearance and reach.\\
Region & 20 & Local depth, motion, support geometry and orientation.\\
Total & 114 & Excludes run identity, future actions, true surface labels and planner identity.\\
\en

\head{Outputs at touchdown and after 0.20\,s}
A multilayer perceptron with one hidden layer of 24 tanh units produces 11 outputs. Two logits predict touchdown and a qualified landing $Q$. Four outputs predict the first-touch error $e$ and the three signed offsets at touchdown. We learn $e$ separately from the offset vector. Five outputs predict the three components of body translation and the final roll and pitch 0.20\,s after issue. The nine regression scales in this order are $(0.04,0.04,0.04,0.04,0.065,0.045,0.03,0.15,0.15)$ in meters or radians.

\head{How the predictor learns to compare targets}
Let $\hat t$ and $\hat q$ denote the predicted probabilities of touchdown and qualification, and $\hat e$ the predicted first-touch error in meters. We combine them into the utility
\[
 \hat u=\hat q+0.25\hat t+0.50\hat t\left[1-\operatorname{clip}_{[0,1]}(\hat e/0.10)\right].
\]
Substituting measured labels gives $u$. For candidates $a,b$, let $\Delta=u_b-u_a$ and $\delta=\hat u_b-\hat u_a$. We average $|\Delta|\operatorname{softplus}(-7\delta\,\operatorname{sign}\Delta)$ over observed pairs with $\Delta\ne0$. This gives more weight to pairs whose outcomes differ more. The loss adds 0.65 times this ranking term to binary cross entropy and smooth $L_1$ on normalized regression targets. We mask missing labels by output, balance weights across terrains and states, and share weight among duplicate candidates.

We standardize the inputs with weighted training statistics, set a lower bound of 0.04 on the standard deviation and clip to $[-6,6]$. We use 100 full-batch AdamW updates with learning rate 0.004, weight decay 0.02 and seed 2279. The planner checks progress and feasibility separately.

\smallnote{The 86 validation pairs evaluate predictions. The 86 decision states in Appendix M come from a separate archive and evaluate choices.}

\page{C}{Predicting the outcome of four commands}
Given an initial stance and four proposed commands, the ensemble predicts how the body and feet will move. During training we use the four commands actually issued. Measured future foot positions serve only as labels.

\head{Inputs to the trees}
For the first command, the single-step model supplies touchdown and qualification probabilities, first-touch error, horizontal touchdown offsets, body translation, roll and pitch. We express horizontal vectors relative to the initial heading and omit the vertical touchdown offset. Five channels encode predicted body motion. Other inputs independently describe the current body state.

\st{lrp{.618\linewidth}}
Feature block & Size & Contents\\\hline
First command & 86 & Joint measurements, tracking and command differences, gravity, angular velocity, leg, target geometry, margins and predictions.\\
Stance and goal & 30 & Bearing, foot positions, available follow-up sites and relative target displacements.\\
Depth tiles & 96 & Valid fraction and mean inverse depth in each cell of a $6\times8$ grid.\\
Commands & 28 & Four leg indicators and a 3-D target displacement per step.\\
\textbf{Total} & \textbf{240} & One evaluation per proposed sequence.\\
\en

We divide the $54\times96$ depth image into $9\times12$ pixel tiles. Depths in $[0.25,1.75)$\,m are valid. The inverse-depth mean uses a denominator of at least one. If a leg moves again, its input displacement starts at its preceding proposed position.

\head{Predicting motion relative to a nominal stance}
At each stage we move one nominal foot to its target, keep the other three in place and set body displacement to the mean foot displacement. The regression target is measured displacement from the initial stance minus this nominal motion, expressed in the initial heading frame. We add the nominal motion back to obtain positions.

The output contains $4\times5\times3=60$ coordinates for the body and four feet, four load indicators and one indicator for the sequence. Each tree returns the mean target vector in the selected leaf. We average over 64 trees. The resulting estimate $\rho$ of support throughout the sequence is uncalibrated.

\head{Which sequences enter the data?}
Consecutive commands must start within one second of each other. The first must match the selected candidate and have a preview and depth observation at most 0.15\,s old. The first three stages end just before the next command. The fourth ends at the next command or after 0.40\,s, whichever comes first. We exclude records cut short before that boundary. Failures before the fourth command are therefore absent from training.

The 2,293 training sequences include 1,071 with a repeated leg. Calibration and test sets contain 1,471 and 961 sequences. We group by registered geometry and exclude duplicate states across splits. Extra Trees uses a feature fraction of 0.7, at least six samples per leaf and seed 11235. Test errors describe eligible sequences.

\head{Reading the load predictions}
Each stage concerns the moving leg, which may recur with a new target. We learn $\rho$ from its own binary label. Multiplying the four individual probabilities would assume independence across stages.

\page{D}{Candidate scores and execution checks}
\head{Scoring a four-step plan}
For a stage to count as supported, the moving foot must touch down after at least 40\,ms in the air and carry more than 1\,N for 20 consecutive physics samples within the stage (Appendix C). Success over all four stages also requires all feet to bear weight together in the final stability test with no disqualifying failure. The landing criterion $Q$ separately tests completion, touchdown accuracy and loading near the target (Appendix F).

Let $d$ be the smallest advance of the body or any foot along the horizontal goal direction $v$. At stage $j$, the predicted final position of foot $i_j$ differs from target $p_j$ by $e_j=\|\hat r_{i_j,j}-p_j\|_2$. The scale $\ell_j=\|p_j-r_{i_j,0}\|_2$ always uses the foot's position at the start of the plan, even if that leg moves twice. The least agreement with a target is $c$. With predicted support probability $\rho$,
\[
 d=\min_k v^\top(\hat r_{k,4}-r_{k,0})_{xy},\quad
 c=\min_j\left[1-\frac{e_j}{\max(\ell_j,0.032\,\mathrm{m})}\right]_0^1,\quad
 J_4(U)=\min(d,d\rho c).
\]
In the forward test, $\mathcal{U}_a$ contains complete plans starting with eligible action $a$. If every set is nonempty, add $10\max_{U\in\mathcal{U}_a} J_4(U)$ to the score of each $a$. Otherwise keep all one-step scores. In full navigation the planner records $J_4$ on copies for analysis. A separate support-transition check can affect execution (Appendix U).

\head{Ranking one step}
The best target for each leg has relative utility zero. The planner also uses the leg's progress $h_i$ from its initial stance, its command count $n_i$ and the signed margin $m_i$ of the projected body inside the triangle of the other feet. The term $e_{\rm ext}$ penalizes predicted fore--aft extension beyond 0.245\,m after removing the nominal offset of each remaining leg. The priority is
\[
 \begin{aligned}
 S_1(i,p)&=\hat u_{i,p}-\max_{p'}\hat u_{i,p'}-20C\\
          &\quad-4(h_i-\min_k h_k)-0.3(n_i-\min_k n_k)\\
          &\quad-4e_{\rm ext}+2[m_i]_{-0.08}^{0.08}.
\end{aligned}
\]
Distances are in meters. For forward steps with fore--aft, lateral and vertical displacements $a,b,z$, desired stride $a_0$ and lateral deviation from nominal stance $b_0$, the base cost is $(a-a_0)^2+1.8b^2+0.8b_0^2+0.10z^2$. Coverage and spacing penalties can increase $C$. For withdrawal, $C$ is the squared horizontal distance from the foot to the proposed target. Equation~\eqref{eq:return} omits terms common to all targets for the same foot in the same stance. Direct returns that pass the execution checks take priority over intermediate steps.

\head{Which proposals reach the controller?}
For some maneuvers, the planner limits the lead over the least advanced leg to 0.30\,m. If the lag exceeds 0.10\,m, it looks for a distinct visible site for the trailing foot that clears other feet by 0.133\,m and reduces the lag to at most 0.14\,m.

For some rear-leg choices, a model estimates safe execution, rear progress and body progress together with trailing supports. The priority is half the sum of the two projected gains minus $0.08(1-\hat p_{\rm safe})$. Patch width, approach direction, predicted joint changes and previews of the next command can override the initial ranking.

All internal selectors retain local physics previews. Even \emph{Geometric} simulates the controller before issuing a command. Appendix K traces how often changes in ranking reach the controller.

\page{E}{Detecting failure and restoring support}
\head{How the planner detects sinking}
For the two examples below, a proprioceptive estimator uses joint and inertial measurements with the raw foot-force inputs set to zero. The load signal is the vertical component of the estimated foot force in the world frame. At both alarms the three other feet had confirmed contact, but the moving foot did not. The alarm uses estimated load even when the moving foot has no confirmed contact. True forces, panel travel and panel identities are hidden.

After clearance exceeds 15\,mm, the test requires a reliable force estimate, acceptable Jacobian conditioning, two prior low readings and three stable feet. At least two must support the body in both observations 20--120\,ms apart, with displacements within 12\,mm of the median.

\st{lrrr}
Signal at decision & Test & Nav2 H0 & Nav3 H1\\\hline
Horizontal target distance (mm) & $<32$ & 5.33 & 14.43\\
Below registered surface (mm) & $>10$ & 30.54 & 12.51\\
Relative descent (mm) & $>4$ & 25.55 & 6.84\\
Estimated vertical load (N) & $\geq20$ and estimator gate & 124.89 & 57.97\\
Alarm time (s) & & 21.460 & 8.880\\
\en

A second check uses samples at most 20.01\,ms apart within 25\,mm horizontally. The foot was already below its target and is now over 2.5\,mm low. Relative descent must exceed 1\,mm and horizontal motion stay below 3\,mm. This triggered on Nav H1. Peak panel travel was 6.24\,mm, a different measure from foot depth below the mapped surface. Impact followed by loss of support can also trigger recovery.

\head{Which sites remain available?}
We store the coordinatewise median of each estimated sole position over 0.20\,s of continuous confirmed support in a valid frame. The norm of the coordinate ranges must stay within 12\,mm. Gaps over 45\,ms restart the window. If the median is less than 25\,mm from the latest site for that foot, only the timestamp changes. We merge failures within 55\,mm, invalidate affected sites and exclude targets within 130\,mm of a hazard. Sites remain available beyond 30\,s. Appendices J and W discuss stored coordinates.

We check reach and clearance from other feet and merge direct targets within 5\,mm. If none is feasible, a step on connected terrain must bring the foot at least 25\,mm closer, leaving $(32,160]$\,mm horizontally and at most 18\,mm in height. All eight withdrawals in Appendix R were direct.

\head{When can planning resume?}
A recorded withdrawal requires 20\,ms of unloading and at least 40\,mm of horizontal motion from the starting position. To resume forward planning, the planner requires continuous registration, four confirmed feet, 3-D distance from the estimated sole to the return target at most 30\,mm, tilt at most $20^\circ$ and angular speed at most 1\,rad/s. The norm of the position ranges must stay within 12\,mm. A failed check or gap over 20.01\,ms restarts the 0.20\,s window. A foot can regain stable support before forward planning resumes. The planner may still move the same foot again.

\page{F}{Simulation, observations and evaluation criteria}
\head{Robot and sensors}
The B2RM carries its folded arm. Physics runs at 500\,Hz and control at 50\,Hz with a nominal 6\,ms actuation delay. The front camera provides $96\times54$ depth images at 10\,Hz, registered at the exposure pose. Depth is clipped at 5\,m. At the native $480\times270$ resolution, $f_x=f_y=245.287$ with principal point $(238.437,132.957)$.

The planner uses the estimated local goal bearing and available sensor history. We freeze the foothold controller at checkpoint 11235. Proportional and derivative gains are 1000/10 for standing and 250/5 for locomotion.

\st{lrrp{.41\linewidth}}
Landmark & World $x$ (m)& World $y$ (m)& Role in evaluation\\\hline
S & $-3.00$ & 0.00 & Full approach and fork\\
B2 & 3.22 & 0.00 & Central start and return destination\\
C2 & 6.18 & 0.00 & Intermediate return platform\\
C1 & 6.18 & 1.58 & Upper crossing destination\\
G & 8.55 & 0.35 & Original mission goal\\
\en
The evaluator uses these coordinates. The colored routes in the map illustrate the runs. Neither is given to the planner.

\head{Physical events, planner decisions and evaluation criteria}
\st{lp{.700\linewidth}}
Quantity & Definition\\\hline
Touchdown & First rise in force above 1\,N after the previously loaded foot unloads. For offline scoring, the simulated sole position is 32\,mm below the foot center along world $z$. Full runs use initial registration. The forward test also translates coordinates once at its start (Appendix Y).\\
Target-face loading & Load on a uniquely identified target face. Overlapping projections can prevent unique identification even for an accurate landing.\\
Qualified landing $Q$ & The command completes. Touchdown occurs on a valid surface within 32\,mm of the target. The foot then carries at least 10\,N within that radius for three consecutive 50\,Hz samples.\\
Stable support & After withdrawal the foot loads a different valid surface above 1\,N for at least 101 consecutive 500\,Hz samples, with position span at most 12\,mm.\\
Resumption & Forward planning resumes once the planner verifies support near a stored site (Appendix~E).\\
Support transfer & A different leg completes a step with valid contact and three samples of sustained load near its target. Touchdown can lie outside the target radius. Appendix I requires transfer after stable support.\\
Arrival at G & The body stays within 0.22\,m horizontally of G and each foot exerts more than 1\,N on the goal platform for the required duration.\\
\en

\head{Timing and failures}
Arrival requires 251 consecutive samples at 500\,Hz, spanning 250 intervals or 0.50\,s. All twelve original arrivals meet the 250-sample criterion 2\,ms sooner. Local gates require 100 samples. A simultaneous failure takes priority over arrival. Loss of localization, a joint guard stop, no valid command or a timeout can end a trial. Evaluation ends at the stop even if rendering continues.

\smallnote{After standing up, we check for protective-floor or trunk contact above 1\,N, body height below 0.18\,m and alignment of body and world vertical axes below 0.5. The joint guard rejects a command before execution if any first joint target differs from the last applied target by more than 0.55\,rad.}

\page{G}{Matched responses to eight alarms and six full routes}
\head{Changing the response to one alarm}
We replayed five Immediate runs from their original starts and checked them against the archived trajectories. Each Step-end replay deferred the response to one selected alarm. For all three H2 events, both replays retained the mid-step recovery at H1. Within each pair, inputs matched through the selected alarm, and joint targets first differed at that sample. All eight failures involved the right front foot.

The table reports simulation times in ms relative to the first panel load above 1\,N. Immediate acts at the alarm. The deferred response time is measured from first load. A dash denotes an event that did not occur before termination or the ten-second cutoff. $I$ denotes Immediate and $E$ denotes Step-end. The last two columns sum time with panel force above 1\,N from just after the alarm to the earlier stop or the cutoff, using 2\,ms per sample for both schedules.
\st{llrrrrrrrr}
 & & & Deferred & \multicolumn{2}{c}{Stable support} & \multicolumn{2}{c}{Transfer} & \multicolumn{2}{c}{Time loaded}\\
Route & Site & Alarm & response & $I$ & $E$ & $I$ & $E$ & $I$ & $E$\\\hline
Nav B2 & H1 & 44 & 204 & 334 & --- & 724 & --- & 6 & 500\\
Nav B2 & H2 & 86 & --- & 396 & --- & 666 & --- & 2 & 1,062\\
Nav2 S & H0 & 40 & 940 & 548 & --- & 1,020 & --- & 0 & 7,316\\
Nav2 B2 & H1 & 64 & 884 & 384 & 1,938 & 4,784 & 2,404 & 14 & 1,198\\
Nav2 B2 & H2 & 64 & --- & 754 & --- & 1,244 & --- & 0 & 4\\
Nav3 S & H0 & 40 & 940 & 548 & --- & 1,020 & --- & 0 & 7,316\\
Nav3 B2 & H1 & 54 & 1,034 & 360 & --- & 1,234 & --- & 8 & 9,476\\
Nav3 B2 & H2 & 106 & --- & 438 & --- & 686 & --- & 2 & 176\\
\en
When the controller replaced a sequence for safety, Step-end waited for the replacement to finish. This happened at both H0 events. Three H2 replays ended before the pending alarm could be processed. The causes were localization loss on Nav, protective-floor contact on Nav2 and the joint guard on Nav3. We retained all three failures.

\smallnote{\textbf{Reading Figure~\ref{fig:lead}.} At H1 on Nav3 from B2, both schedules detected the failure at 54\,ms. Appendix R distinguishes the foot trajectory from the separate command to the return site. With Immediate, the right front foot regained stable support at 360\,ms, forward planning resumed at 494\,ms and the left front foot completed the next support transfer at 1.234\,s. In the first 10\,s from initial loading, the left front, left rear and right rear legs completed 7, 3 and 7 steps, respectively. With Step-end, none of these legs completed a step.}

\head{Changing the response throughout a route}
All six routes count, including Nav from S where the robot avoided the panels. Times include standing up. Progress measures the reduction in distance to G. As a post hoc check, keeping only the first failure in each run gives 5/5 versus 1/5 continuations. Also dropping either shared H0 event gives 4/4 versus 1/4. These subsets reuse the same observations.
\st{lrrrrl}
&\multicolumn{2}{c}{Duration (s)}&\multicolumn{2}{c}{Progress (m)}&\\
Route & $I$ & $E$ & $I$ & $E$ & Step-end outcome\\\hline
Nav S &188.05&188.05&11.406&11.406&Goal, no alarm\\
Nav B2 &109.51&8.60&5.220&0.178&Joint guard\\
Nav2 S &194.73&29.46&11.376&0.996&Left front foot outside tolerance\\
Nav2 B2 &102.38&150.00&5.179&0.154&Timeout\\
Nav3 S &191.37&29.46&11.441&0.996&Left front foot outside tolerance\\
Nav3 B2 &90.58&150.00&5.235&0.201&Timeout\\
\en
\smallnote{Immediate reached G on all six routes. On Nav from S, the two schedules issued the same 532 commands. On Nav2 from B2, Step-end completed the H1 transfer and finished the local window 29\,mm closer to G, but the full run issued only ten commands before timing out.}

\page{G.1}{Earlier comparison of three responses}
\par\noindent\makebox[\linewidth][c]{%
  \includegraphics[width=.87\linewidth]{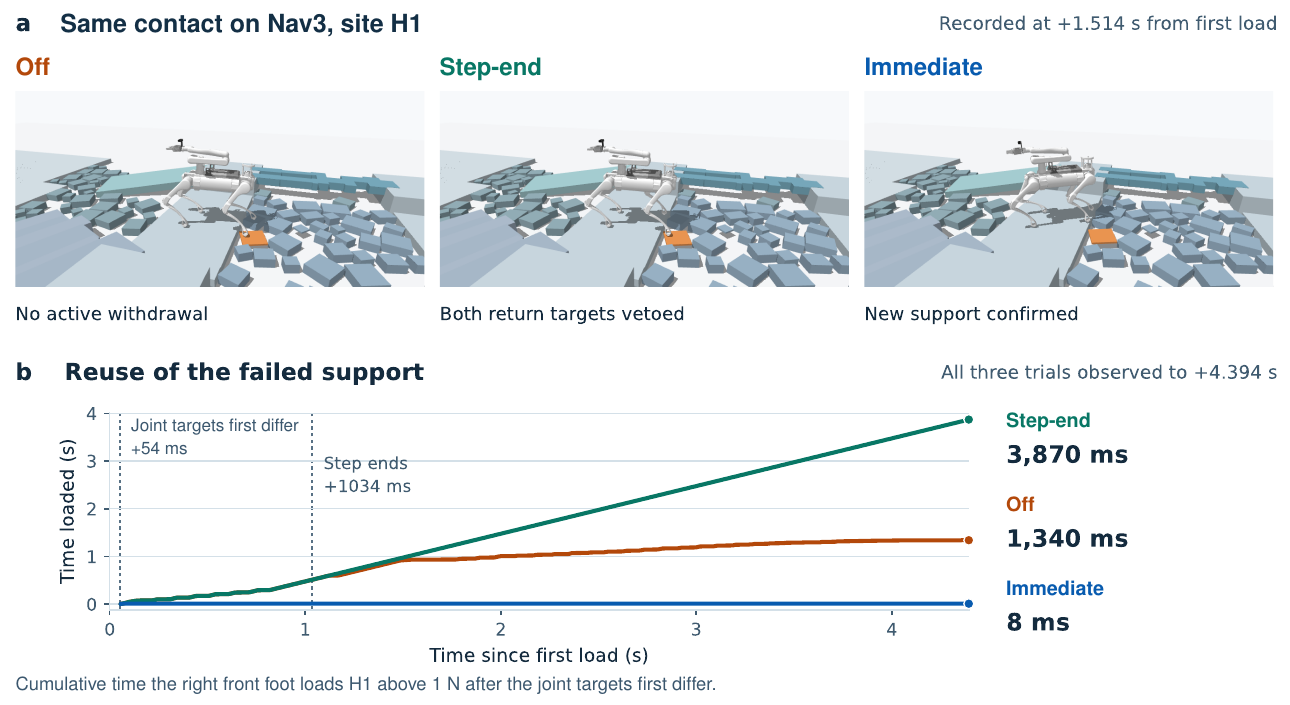}%
}\par
\smallnote{\textbf{Figure S1.} With the earlier planner, the right front foot loads the sinking panel H1 on Nav3. The three images show the same time since the foot first bore weight on H1. Immediate can withdraw the foot during the step. Step-end waits for completion and rejects both return candidates shown. Off suppresses the response and omits the alarm from the step completion signal. The curves show cumulative time under load on H1 after the joint targets diverge.}

\head{How long does the foot load the panel again?}
These earlier tests use the right front foot (FR). We measure elapsed time from its first normal force above 1\,N on the panel. Let $F^a_{is}(k)$ be the normal force of foot $i$ on surface $s$ under response $a$. We begin counting after the first difference in joint targets between Immediate and Off at $t_d$. We stop at $t_c$, the earliest scored stop across responses or the ten-second limit, whichever comes first.
\[
 L^a_s=0.002\sum_{k:\ t_d<t_k\leq t_c}\mathbf{1}\{F^a_{is}(k)>1\ {\rm N}\}\quad{\rm s}.
\]
All three responses share the same interval at each site. We count only time above threshold. We assess continued walking separately over the full ten-second test.

\st{llrrrrrl}
Site & Response & Divergence (s) & End (s) & Samples & $L^a_s$ (ms)& Gain (m)& Outcome\\\hline
H0 & Immediate & 21.460 & 22.060 & 0 & 0 & 0.837 & Pass\\
H0 & Step-end & 21.460 & 22.060 & 6 & 12 & 0.036 & Guard\\
H0 & Off & 21.460 & 22.060 & 6 & 12 & 0.036 & Guard\\
H1 & Immediate & 8.880 & 13.220 & 4 & 8 & 0.476 & Pass\\
H1 & Step-end & 8.880 & 13.220 & 1,935 & 3,870 & 0.068 & No transfer\\
H1 & Off & 8.880 & 13.220 & 670 & 1,340 & 0.120 & Queue stop\\
\en
\smallnote{Divergence and End are $t_d$ and $t_c$ on the simulation clock. The sample count includes readings above 1\,N. Gain measures progress toward G until each trial ends. At H0 both controls propose a joint change of 0.555\,rad, exceeding the 0.55\,rad limit.}

\page{H}{Near-rigid panels and alternative return sites}
\head{Which responses change?}
The earlier three-way comparison retained sensing and low-level balance control. Off also changed the completion signal and a wait for position confirmation.

\st{lccc}
Capability & Immediate & Step-end & Off\\\hline
Sensing, periodic planning and joint control & Yes & Yes & Yes\\
Access to past supports & Yes & Yes & Yes\\
High-level response to the current anomaly & Immediate & Deferred & Disabled\\
Interrupt the current command on alarm & Yes & No & No\\
Anomaly-driven exclusion and return & Yes & Deferred & No\\
Alarm reported to the planner & Yes & Deferred & No\\
Joint-target protection & Yes & Yes & Yes\\
\en

\head{What happens when the panel barely moves?}
We make the designated panels nearly rigid and keep the same starts and test steps. Peak is the largest absolute panel displacement in mm during observation. Alarm refers only to the designated step. Withdrawal and resumption of forward planning can occur on a later step.

\st{llrrrrrrrr}
Site & Response & Peak & Alarm & Return (s) & Resumption (s) & Steps & Gain (m) & Alive & Pass\\\hline
H0 & Immediate & 0.000 & 0 & --- & --- & 23 & 0.620 & 1 & 1 \\
H0 & Off & 0.000 & 0 & --- & --- & 26 & 0.696 & 1 & 1 \\
H0 & Step-end & 0.000 & 0 & --- & --- & 23 & 0.620 & 1 & 1 \\
H1 & Immediate & 0.001 & 0 & 10.320 & 10.700 & 9 & 0.264 & 1 & 1 \\
H1 & Off & 0.001 & 0 & --- & --- & 8 & 0.219 & 1 & 1 \\
H1 & Step-end & 0.001 & 0 & 10.520 & --- & 3 & 0.162 & 1 & 1 \\
\en
\smallnote{Times are absolute. A peak of 0.000 is below rounding resolution. The Steps column counts steps by other legs. A dash means we observed no such event.}

With the earlier planner, H1 command 8 triggered no alarm, but command 12 led to unnecessary withdrawals. On near-rigid H0, no alarm was expected. Even so, Off skipped a wait for confirmation of the initial coordinate frame and issued command 47 at 21.940\,s, 80\,ms early. Restoring the wait recovered the time and leg, but the target still differed by 56\,mm. Off cannot isolate the effect of timing.

The original near-rigid results were 1/2 for Immediate, 1/2 for Step-end and 2/2 for Off. After tightening the preview margin we reran only the two H1 cases stopped by the joint guard. Both then passed. These historical reruns do not enter Table~\ref{tab:timing}.

\textbf{Navigation planner.} At near-rigid H0 on Nav2 and H1 on Nav3, both instrumented schedules reproduced the unmodified run sample for sample through 31.48 and 18.90\,s, respectively. Neither command 8 nor 12 on Nav3 triggered an alarm.

\head{Trying nearby sites first}
Another variant tests three nearby targets before consulting memory. Across two yielding and two near-rigid cases, three alarms occurred, including the later one at H1. No nearby target passed the checks. All four physical trajectories matched Immediate. The test measures whether the existing checks admit a local alternative. The interface lacks independent force probing and tripod control, precluding a comparison with the active load assessment of Medeiros et al.~\citep{medeiros}.

\page{I}{Short withdrawals and the choice of a return site}
\head{Can another leg move after the foot regains support?}
In the short H1 tests, the foot must unload and regain stable support off the failed panel. A different leg must then complete a step. The robot must remain operational for ten seconds after the trials branch. Appendix G.1 allows support transfer anywhere in its window. These trials use a dedicated recovery configuration. The Nav3 H1 trials share their initial history with the timing test and cannot count as another independent encounter.

\st{llrrrrrr}
Course & History & Load & Issue & Stable & Resumption & Transfer & Pass\\\hline
Nav B2 & Load-qualified & 8.056 & 8.200 & 8.488 & 8.540 & 9.220 & 1 \\
Nav B2 & Position only & 8.056 & 8.200 & 8.488 & 8.540 & 9.220 & 1 \\
Nav B2 & No history & 8.056 & --- & --- & --- & --- & 0 \\
Nav2 B2 & Load-qualified & 8.716 & 8.900 & 9.104 & 9.160 & 12.560 & 1 \\
Nav2 B2 & Position only & 8.716 & 8.900 & 9.104 & 9.160 & 12.560 & 1 \\
Nav2 B2 & No history & 8.716 & 9.020 & --- & --- & --- & 0 \\
Nav3 B2 & Load-qualified & 8.826 & 9.020 & 9.188 & 9.240 & 9.440 & 1 \\
Nav3 B2 & Position only & 8.826 & 9.020 & 9.188 & 9.240 & 9.440 & 1 \\
Nav3 B2 & No history & 8.826 & 9.420 & --- & --- & --- & 0 \\
\en
\smallnote{All times use the simulation clock in seconds. Stable marks stable support and Transfer marks the first subsequent support transfer. A dash indicates no observed event. The \emph{No history} variant retains the current stance and visible geometry.}

Load-qualified and Position only select the same nearby target and succeed on all three layouts. With No history, the joint guard rejects one proposal and two trials end in physical failure. These short tests end before goal arrival can be evaluated.

\head{Choosing among five sites during a complete B2-to-G run}
In a separate Nav2 comparison (Appendix W), the first 56 commands match. The right front foot triggers an alarm on H2 at 35.84\,s. Both lists contain the same five entries. Their order and some stored coordinates differ. Ranking the sites and choosing the most recent site yield targets 153.08\,mm apart on the same block.

\st{lrr}
Observation & Several sites & Most recent\\\hline
History entry / issue (s) & 33.36 / 35.94 & 35.62 / 36.10\\
Stable support (s) & 36.530 & 36.302\\
Smallest online peak error (mm) & 27.11 & 33.10\\
Smallest matched physical peak error (mm) & 25.18 & 32.34\\
Resumption (s) & 36.78 & ---\\
Outcome (251 samples) & G at 99.848\,s & Timeout at 150\,s\\
\en
We minimize the peak error across eligible 0.20\,s windows. The physical check uses the foot's measured position at the historical time. The most recent site regains stable support first, yet its online error exceeds the 30\,mm limit for resuming forward planning. Both policies choose identically on the other layouts. Removing load qualification separately at this encounter leaves the chosen site unchanged. The policies differed in both the ordering of the sites and some stored coordinates, so this comparison cannot isolate the effect of ranking alone.

An earlier pilot also regains support on H2 but cannot resume forward planning at 30.79\,mm. The pilot and the successful Nav2 run reach H2 through different decisions.

\page{J}{Backing from C2 to B2 with stored footholds}
\par\noindent\makebox[\linewidth][c]{\includegraphics[width=.98\linewidth]{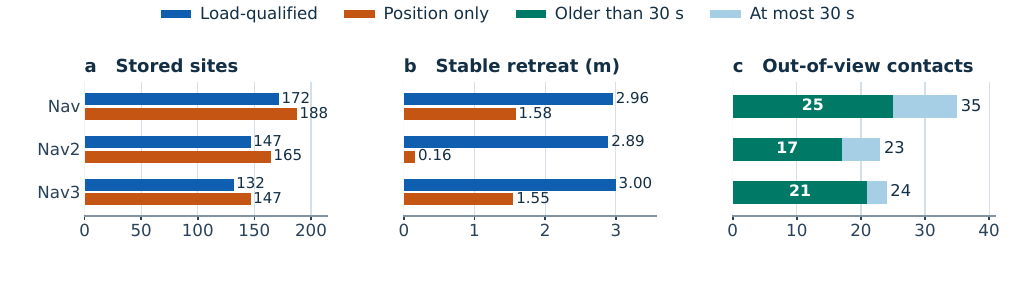}}\par
\smallnote{\textbf{Figure S2.} Position only stores more sites but leads to shorter returns. (a) Sites stored at C2. (b) Longest stable backward travel. (c) Contacts on discrete supports during the Load-qualified return when the previous foot position is outside the camera view. White numbers count contacts with records older than 30\,s. Labels at right show totals.}

\st{llrrrrrrl}
Course & History & Switch & Stop & Sites & Stable (m)& Yaw ($^\circ$)& Applied$^\ast$ & Return\\\hline
Nav B2 & Load-qualified & 76.70 & 128.084 & 172 & 2.956 & 28.3 & 0.550 & True \\
Nav B2 & Position only & 76.70 & 104.860 & 188 & 1.582 & 25.0 & 0.550 & False \\
Nav B2 & No history & 76.70 & 96.260 & 0 & 0.641 & 14.8 & 0.550 & False \\
Nav2 B2 & Load-qualified & 70.24 & 134.670 & 147 & 2.893 & 26.8 & 0.549 & True \\
Nav2 B2 & Position only & 70.24 & 74.900 & 165 & 0.160 & 24.4 & 0.549 & False \\
Nav2 B2 & No history & 70.24 & 86.740 & 0 & 0.751 & 19.0 & 0.549 & False \\
Nav3 B2 & Load-qualified & 56.76 & 106.134 & 132 & 2.998 & 22.3 & 0.546 & True \\
Nav3 B2 & Position only & 56.76 & 83.180 & 147 & 1.550 & 26.1 & 0.546 & False \\
Nav3 B2 & No history & 56.76 & 75.580 & 0 & 0.399 & 29.0 & 0.546 & False \\
\en
\smallnote{Switch and Stop use absolute seconds. Sites gives the number of stored positions at the switch. Stable is the largest decrease in world $x$ during a 40\,ms interval of four-foot support. $^\ast$Largest accepted change in joint target in radians, rounded to three decimals. We exclude rejected proposals.}

With load-qualified memory, the robot completed the return in approximately 51\,s on Nav, 64\,s on Nav2 and 49\,s on Nav3. The previous foot position was outside the camera's field of view for 82 contacts. In 63 of these, the stored position was more than 30\,s old.

\head{What ended the other trials?}
With Position only, the joint guard rejected proposed changes of 0.637, 0.831 and 0.727\,rad at the left rear calf joint on Nav, Nav2 and Nav3, respectively. With No history, a right rear joint triggered the guard on Nav, the right rear foot missed its foothold in a 51.9\,mm gap on Nav2, and localization failed on Nav3. Neither support next to the gap moved. A missed foothold can provoke a response similar to sinking.

After all four feet load C2 for 251 samples, we switch the goal to B2. Heading stays within $30^\circ$ and the planner selects each leg and target online. Within each layout all variants share one implementation. We revised it between layouts. Both load screening and coordinates vary. Appendix W studies B2-to-G runs. An earlier one-meter task yielded no successes in nine trials and at most 0.0683\,m of stable travel. Both task and implementation changed.

\page{J.1}{Separating past loading from stored position}
\head{A common set of past contacts}
The schemes in Appendix J differed in which locations they kept and how they represented a location. To vary these choices separately, we first stored each foot's positions whenever the span over four samples was at most 8\,mm. Positions within 25\,mm were grouped into one site. A site could retain its first stable center or its latest stable position. The center used the componentwise median of the earliest qualifying stable interval, falling back to the earliest four stable samples if no longer interval was available.

At retrieval, the optional load filter required eleven consecutive samples of confirmed support with position span at most 12\,mm. Switching the filter off removed that requirement. Each paired comparison held the coordinate rule, candidate construction, exclusion radius, ranking and execution checks fixed. Both variants had access to past positions.

\head{When did the filter change an executed command?}
Each row covers three layouts. The same layouts recur across rows. A change counts once per pair if at least one dispatched command differed. The distance column gives the paired mean change in maximum stable backward distance when the filter was enabled.
\st{llrrrl}
Task & Stored position & Changed & Success, on & Success, off & Distance change\\\hline
Forward to G & Center & 0/3 & 1/3 & 1/3 & ---\\
Forward to G & Latest & 0/3 & 0/3 & 0/3 & ---\\
Back to B2 & Center & 1/3 & 0/3 & 0/3 & $-0.051$\,m\\
Back to B2 & Latest & 3/3 & 0/3 & 0/3 & $-0.132$\,m\\
\en
All twelve backward trials reached the turnaround platform C2. We switched the goal to B2 without resetting the robot, kept heading within $30^\circ$ as a requirement, and allowed 180\,s including the outward trip. None met the return criterion. With the latest position, the three distance changes were $-0.701$, $+0.040$ and $+0.265$\,m. The response varied across layouts.

\head{Changing the stored position}
Switching between the center and the latest position changed the forward command sequence in all six comparisons. Only Nav2 changed its arrival outcome. On Nav at H1, the two positions for one site were 129.891 and 133.593\,mm from the failed site. The center fell inside the 130\,mm exclusion radius. The latest position permitted a return, but the robot later timed out.

\head{Relation to the original implementation}
Constructing a common position history changed how sites were recorded. With the original memory, the navigation planner reached G from B2 on all three layouts. In three additional backward runs using the original retrieval rule, only Nav reached B2. The outward trajectories on Nav2 and Nav3 had already changed relative to Appendix J. Those original three successful crossings describe their own starting histories and planner configurations. They cannot identify a benefit of the load filter alone.

\page{K}{From candidate ranking to joint targets}
\head{How we chose the twelve starting states}
Of 2,346 commands in six earlier navigation runs, 533 have multiple candidates. In the initial screen, 97 allow complete four-step scoring. Of the 35 in the selected challenge regions, eight yield different top choices. We include both agreements and disagreements in the twelve states, four each on stepping stones, approaches and descents. None tests a beam transition. All twelve have multiple candidates. Only commands 124, 127 and 198 lack complete four-step scoring at the first decision. At each start we apply the same sensor-based correction to all variants (Appendix Y).

\par\noindent\makebox[\linewidth][c]{\includegraphics[width=.995\linewidth]{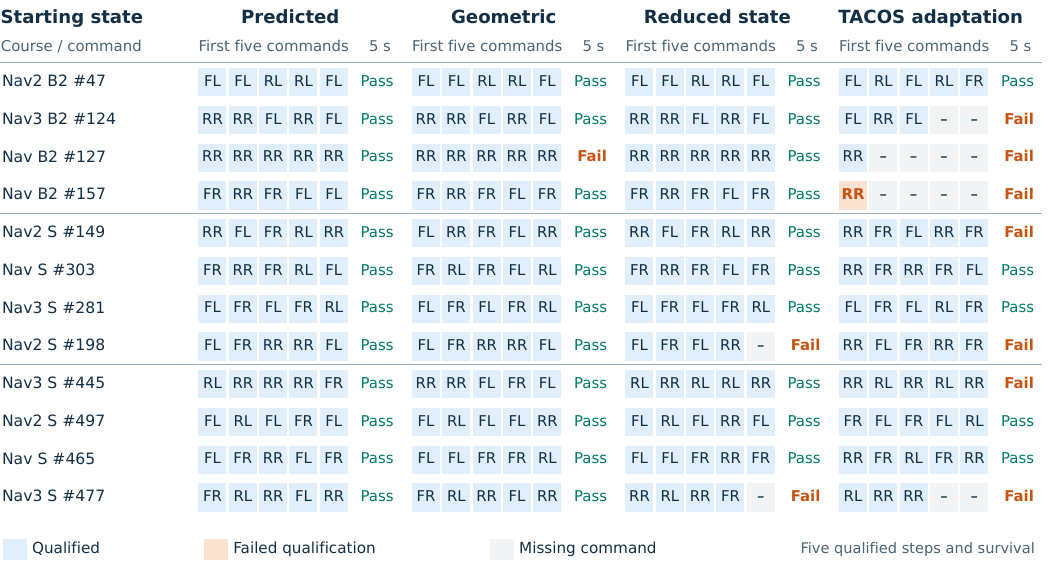}}\par
\smallnote{\textbf{Figure S3.} Each group shows which leg moves on each of the first five commands and whether the robot passes the five-second test. Blue marks a qualified landing. A missing or inaccurate step breaks the sequence. A robot can still stop after five qualified steps. Requiring two distinct legs among passing rows leaves 11, 11, 9 and 5 in column order. At command 127 on Nav, Predicted and Geometric repeatedly choose the right rear leg.}

\head{How often does a change in ranking affect execution?}
\st{lrrrrr}
Versus Predicted & Top choice & First command & Both & Joint targets & Same start$^\ast$\\\hline
Geometric & 6 & 3 & 1 & 10 & 7\\
Reduced state & 4 & 3 & 1 & 9 & 6\\
\en
\smallnote{Counts out of twelve. The first two counts compare top choices before checks and commands at issue. The third counts overlap. The fourth counts a joint-target difference at any update. $^\ast$Of these, how many began with an identical command?}

Reduced state retains state-dependent geometry. We retrain the MLP with 19 inputs instead of 114 and the trees with 124 instead of 240. Earlier versions passed 0/12 with Predicted, 2/12 with Geometric and 1/12 with Reduced state. We revised candidate generation, follow-up scoring, previews and command selection on these states. All three now share that revision. The changes between versions cannot isolate any one component.

\page{L}{First touchdown and the five-second test}
\head{Which foot moves first?}
Each cell gives the leg and first-touch error in mm. The four digits follow column order (Predicted, Geometric, Reduced state, TACOS). A 1 requires five qualified commands from the start and continued operation for five seconds. Groups of four rows cover stepping stones, approaches and descents.

\st{lrrllllc}
Course & ID & Cut (s) & Pred. & Geom. & Red. & TACOS & Pass\\\hline
Nav2 B2 & 47 & 32.00 & FL / 13.7 & FL / 13.7 & FL / 13.7 & FL / 13.5 & \texttt{1111} \\
Nav3 B2 & 124 & 47.58 & RR / 21.5 & RR / 21.5 & RR / 21.5 & FL / 24.2 & \texttt{1110} \\
Nav B2 & 127 & 51.84 & RR / 9.3 & RR / 9.3 & RR / 9.3 & RR / 9.4 & \texttt{1010} \\
Nav B2 & 157 & 63.64 & FR / 8.5 & FR / 8.5 & FR / 8.5 & RR / 12.5 & \texttt{1110} \\
Nav2 S & 149 & 54.10 & RR / 13.4 & FL / 21.5 & RR / 13.4 & RR / 25.6 & \texttt{1110} \\
Nav S & 303 & 100.54 & FR / 7.3 & FR / 7.3 & FR / 8.4 & RR / 19.2 & \texttt{1111} \\
Nav3 S & 281 & 102.60 & FL / 5.4 & FL / 2.9 & FL / 5.4 & FL / 8.6 & \texttt{1111} \\
Nav2 S & 198 & 71.06 & FL / 24.9 & FL / 24.9 & FL / 24.9 & RR / 14.9 & \texttt{1100} \\
Nav3 S & 445 & 161.66 & RL / 9.5 & RR / 9.0 & RL / 17.7 & RR / 20.9 & \texttt{1110} \\
Nav2 S & 497 & 177.92 & FL / 28.1 & FL / 28.1 & FL / 28.1 & FR / 4.7 & \texttt{1111} \\
Nav S & 465 & 159.38 & FL / 8.4 & FL / 8.4 & FL / 8.4 & RR / 6.2 & \texttt{1111} \\
Nav3 S & 477 & 173.30 & FR / 14.2 & FR / 14.2 & RR / 13.5 & RL / 20.8 & \texttt{1100} \\
\en

\head{Paired outcomes}
Codes 11, 10, 01 and 00 mean both pass, only Predicted passes, only the comparator passes or both fail. The difference is $100(n_{10}-n_{01})/n$ percentage points. For commands 2--5, we include only states where both first commands qualify. Other rows use all twelve states.

\st{llrrrrrr}
Comparator & Criterion & $n$ & 11 & 10 & 01 & 00 & Effect\\\hline
Geometric & First four qualify & 12 & 12 & 0 & 0 & 0 & 0.0\\
Geometric & Commands 2--5 & 12 & 12 & 0 & 0 & 0 & 0.0\\
Geometric & Five and survive & 12 & 11 & 1 & 0 & 0 & $+8.3$\\
Geometric & Also two legs & 12 & 11 & 0 & 0 & 1 & 0.0\\
Reduced state & First four qualify & 12 & 12 & 0 & 0 & 0 & 0.0\\
Reduced state & Commands 2--5 & 12 & 10 & 2 & 0 & 0 & $+16.7$\\
Reduced state & Five and survive & 12 & 10 & 2 & 0 & 0 & $+16.7$\\
TACOS & First four qualify & 12 & 8 & 4 & 0 & 0 & $+33.3$\\
TACOS & Commands 2--5 & 11 & 8 & 3 & 0 & 0 & $+27.3$\\
TACOS & Five and survive & 12 & 5 & 7 & 0 & 0 & $+58.3$\\
\en
We added the two-leg check because a robot could repeat one leg. Requiring two or more legs among the first five commands leaves 11, 11, 9 and 5 passes in column order. At command 445 on Nav3, Geometric lands within 9.05\,mm of the target. Its projection overlaps the first stair. The step qualifies, though we cannot uniquely identify the target surface.

Of 19 comparisons against Predicted with different joint targets, 13 start with the same placement. In 16, physical previews of common candidates agree. The other three share no preview candidate. A joint difference can arise well after the first command.

\page{M}{Forecast accuracy and the role of body motion}
\head{Prediction on grouped data}
Brier scores measure errors in the probability of a qualified landing for one command and joint support for four. Distance gives mean absolute error in the predicted first-touch error for one command and final foot-position error for four. Body measures horizontal translation error. Lower is better.

\st{llrrrr}
Split & State & Examples & Brier & Distance (mm) & Body (mm)\\\hline
One-step validation & Full & 86 pairs & 0.0932 & 8.51 & 10.48\\
& Reduced & 86 pairs & 0.1156 & 10.20 & 10.47\\
Four-step calibration & Full & 1,471 & 0.15809 & 9.68 & 16.64\\
& Reduced & 1,471 & 0.16886 & 9.72 & 16.21\\
Four-step test & Full & 961 & 0.14502 & 9.65 & 19.65\\
& Reduced & 961 & 0.14522 & 9.71 & 19.37\\
\en

In 2,298 aligned samples from earlier navigation runs, the learned forecast has a mean body error of 29.77\,mm. A nominal model that moves the body by one quarter of the proposed foot displacement has an error of 18.68\,mm. These data and scoring rules differ from grouped validation. Predicting landing quality accurately need not yield an accurate estimate of body motion.

\head{Did a different choice improve subsequent steps?}
At 24 of 86 archived states, at least one alternative changes the outcome of subsequent steps. The earlier learned selector changes 16 choices. Geometric achieves four qualified commands at 84 states and the learned selector at 75. Both first commands qualify at 80 states. Of these, the next four qualify at 78 and 74 states, respectively. In eight additional matched trials, differences in top choice never change the first issued command.

\head{Which comparisons isolate the body forecast?}
\st{lp{.67\linewidth}}
Change & Information retained or changed\\\hline
Reduced state & Both predictors still estimate body motion. Registration, reach and control still use the state.\\
Geometric & The ranking drops all learned scores together. Physical previews still check execution.\\
Earlier simplified model & Nominal motion replaces the single-step body forecast. A smaller ensemble drops five body inputs and twelve outputs. Foot and contact predictions remain.\\
\en
In the simplified navigation test, all three selectors, including the one with nominal body motion, reach G from zero of the six starts. Appendix V tests a different substitution that keeps the four-step model. The landing results in Appendix L isolate neither predicted translation nor $J_4$. Even a good prediction may concern a candidate that fails a later check.

\head{Touchdown during navigation}
In 2,302 aligned examples from earlier runs, predicted touchdown locations miss the measured locations by 55.89\,mm on average. Using the commanded points gives 51.50\,mm. These errors measure location after command selection. The single-step distance column above measures how accurately the model predicts the magnitude of a landing error on paired candidates.

\page{M.1}{Body forecasts and early command revision}
\head{Does the body forecast change the step the robot executes?}
We varied the explicit prediction of body translation and orientation only for the first command in each of twelve five-second windows (Appendices K and L). Both selectors had current proprioception, the same geometry, the same initial coordinate correction, physical previews and the same continuation policy. Each branch ran from its own subsequent observations.

The four-step predictor also reads the body forecast. A direct substitution would have changed foot predictions for 3,014 of 3,444 sequences and contact predictions for 2,779. To isolate the body outputs, both selectors used the same nominal body motion to obtain foot and contact predictions. Only one used the learned body forecast for the body terms of the score. This differs from replacing the predictor throughout navigation (Appendix V).

\st{lrr}
Outcome & Nominal body motion & Learned body forecast\\\hline
First command qualified & 12/12 & 12/12\\
Commands 2--5 all qualified & 12/12 & 12/12\\
Five qualified steps and active at 5\,s & 12/12 & 12/12\\
Also required at least two legs & 11/12 & 11/12\\
Mean progress (m) & 0.211 & 0.211\\
\en
Across 1,240 initial candidates, 627 were eligible and 32 changed score. Preview order changed in two states, but no pair differed in first leg, target or dispatch time. The joint targets agreed throughout each window. The conditional comparison among different first actions therefore has no observations. Agreement here cannot establish equivalence on other states.

\head{Does acting on a prediction error help?}
We examined a separate trigger in an earlier planner (Appendix S). The threshold was the 308th ordered residual among 385 archived samples, approximately 38.14\,mm. Of 65 eligible windows, 17 exceeded it. We used the first actionable crossing on each of the two affected routes. The trigger advanced command dispatch by 100 and 60\,ms in simulation. The corresponding computations took 6.96 and 4.31\,s of wall time.

\st{llll}
Dispatch and command & Nav B2 & Nav2 B2 & Arrivals\\\hline
Scheduled, original & Goal & Goal & 2/2\\
Early, revised & Joint guard & Joint guard & 0/2\\
Early, original (offline) & Joint guard & Joint guard & 0/2\\
Scheduled, revised (offline) & Joint guard & Protective floor & 0/2\\
\en
The two offline conditions substituted commands from the other branch. None of the four targets was available in the receiving candidate set, and issuing the original command early required future information. These tests probe sensitivity to command and time jointly. The six yielding runs with the navigation planner exposed no comparable waiting opportunity among 2,423 commands.

\page{N}{Arrival at the goal under two ground conditions}
\head{One run per layout, starting platform and panel condition}
All twelve runs used Immediate. At each start on each development layout, we changed how the panels responded to load. We kept the planner settings, controller, calibration and prediction models fixed throughout, with no retraining between runs. The six yielding runs are the Immediate runs in Appendix G. The robot began prone and had 240\,s from S or 150\,s from B2 to reach G, including the time to stand up.

\st{llrrrrrr}
Start & Surface & Arrival (s) & Commands & Panels & Max gap (mm) & Min load (N) & Jump (rad)\\\hline
Nav S & Yielding & 188.054 & 532 & 0 & 211.847 & 57.02 & 0.549776\\
Nav S & Near-rigid & 188.054 & 532 & 0 & 211.847 & 57.02 & 0.549776\\
Nav B2 & Yielding & 109.510 & 305 & 2 & 179.844 & 43.41 & 0.549838\\
Nav B2 & Near-rigid & 91.028 & 243 & 2 & 190.990 & 102.01 & 0.548114\\
Nav2 S & Yielding & 194.728 & 533 & 1 & 219.964 & 45.35 & 0.548932\\
Nav2 S & Near-rigid & 187.986 & 613 & 1 & 219.722 & 73.35 & 0.549793\\
Nav2 B2 & Yielding & 102.384 & 270 & 2 & 199.814 & 77.87 & 0.549581\\
Nav2 B2 & Near-rigid & 81.680 & 255 & 2 & 219.919 & 147.48 & 0.534468\\
Nav3 S & Yielding & 191.372 & 518 & 1 & 129.000 & 43.67 & 0.549439\\
Nav3 S & Near-rigid & 176.494 & 587 & 1 & 219.813 & 133.89 & 0.546839\\
Nav3 B2 & Yielding & 90.584 & 265 & 2 & 167.837 & 113.92 & 0.546305\\
Nav3 B2 & Near-rigid & 109.488 & 333 & 2 & 219.892 & 52.68 & 0.541496\\
\en
\smallnote{The Panels column counts distinct designated panels loaded above 1\,N. Max gap is the largest horizontal distance from the body to G during the final 251 samples. Min load is the lowest force across all feet and all 251 samples. Jump is the largest accepted change in any joint target over the entire run.}

\head{Why first contact with the goal platform is insufficient}
For arrival, the body must stay within 220\,mm of G horizontally and each foot must exert more than 1\,N on the goal platform for 251 consecutive samples at 500\,Hz (0.50\,s). A single violation resets the count. On Nav from S, the first foot touched the platform at 170.414\,s. The count reached 250 at 188.052\,s and 251 at 188.054\,s.

On Nav2 from S with yielding panels, the largest gap during this interval was 219.964\,mm. The largest accepted joint change in the table also approached the 0.55\,rad limit. The runs leave little margin for tighter thresholds.

\head{Which parts of the course did the robot cross?}
The contact records for every S run show the approach, ramp, B1, beams, C1, stair exit and G in order. Every B2 run crosses the central field and visits C2 before G. The robot passes all eighteen local gates. Appendix P compares the nine yielding cases with other methods. An earlier panel response can affect the state at a later gate. On Nav2 and Nav3 from S, the two panel conditions give different states at both handoffs.

\head{How we changed the panel response}
Each panel slides vertically. On Nav, H1 and H2 each have mass 0.30\,kg, travel 80\,mm, stiffness 180\,N/m and damping 18\,N\,s/m. On Nav2 and Nav3 we reduced H1 travel to 30\,mm and increased damping to 240\,N\,s/m. H2 kept its original settings. H0 on the approach has mass 0.50\,kg, travel 96\,mm, damping 3\,N\,s/m and friction loss 12\,N.

For the near-rigid condition, the simulator sets the slide armatures to $10^{10}$ at the first integration step with panel load, preserving the integration state. Before that step, body and foot states, forces and panel positions match in all five pairs that load a panel. On Nav from S the robot never loads a panel, so both runs are identical.

\page{O}{Adapting FDM and TGI to the simulated robot}
\head{FDM with model predictive path integral control (MPPI)}
We adapted the architecture of Roth et al.~\citep{roth} (revision \fn{06f5d803}) to the B2RM. A causal depth model trained for this platform on 10,240 episodes (epoch 6) predicts the outcomes of velocity sequences. A visual BasicLoco controller (checkpoint 26399) tracks the selected velocities. MPPI evaluates ten half-second steps with two rounds of 256 samples, balancing progress toward G against risk. It receives no path through the course.

For six starts from rest, we matched the simulated body, payload, terrain, preparation, goal vector, inertial heading and command timing. Each system estimated its own position. We verified that the interface delivered the intended command in all 64 logged decisions. Replacing the model with constant-velocity motion and removing risk changed all 64 decisions. Removing risk alone changed 61 by more than $10^{-3}$ in the command comparison. The adapter thus used the learned outputs in selecting commands.

\st{lrrrr}
Layout & Ours S (s) & FDM S (s)& Ours B2 (s) & FDM B2 (s)\\\hline
Nav  &188.052 &11.570 &109.508 &5.610\\
Nav2 &194.726 &6.118  &102.382 &5.354\\
Nav3 &191.370 &6.118  &90.582 &7.094\\
\en
All runs used yielding panels. Our times mark arrival under the earlier 250-sample rule, 2\,ms before the 251-sample times in Appendix N. Every FDM time marks first foot contact with the protective floor below the course. These different endpoints preclude a speed comparison. All outcomes occurred before a common retrospective cutoff of 300\,s. We did not equalize training or computational budgets.

\head{TGI with a local goal}
The original platform configuration of Heyrman and Hutter~\citep{tgi} (revision \fn{7dc5dbe0}) was incompatible with the available simulation dependencies. We ported the quadruped training procedure to a MuJoCo B2RM backend. TGI uses learned dynamics, ideal terrain queries and imagined rollouts to train a policy that maps observations and a local goal to joint actions. We scored only executed trials of this port.

\par\noindent\makebox[\linewidth][c]{\includegraphics[width=.72\linewidth]{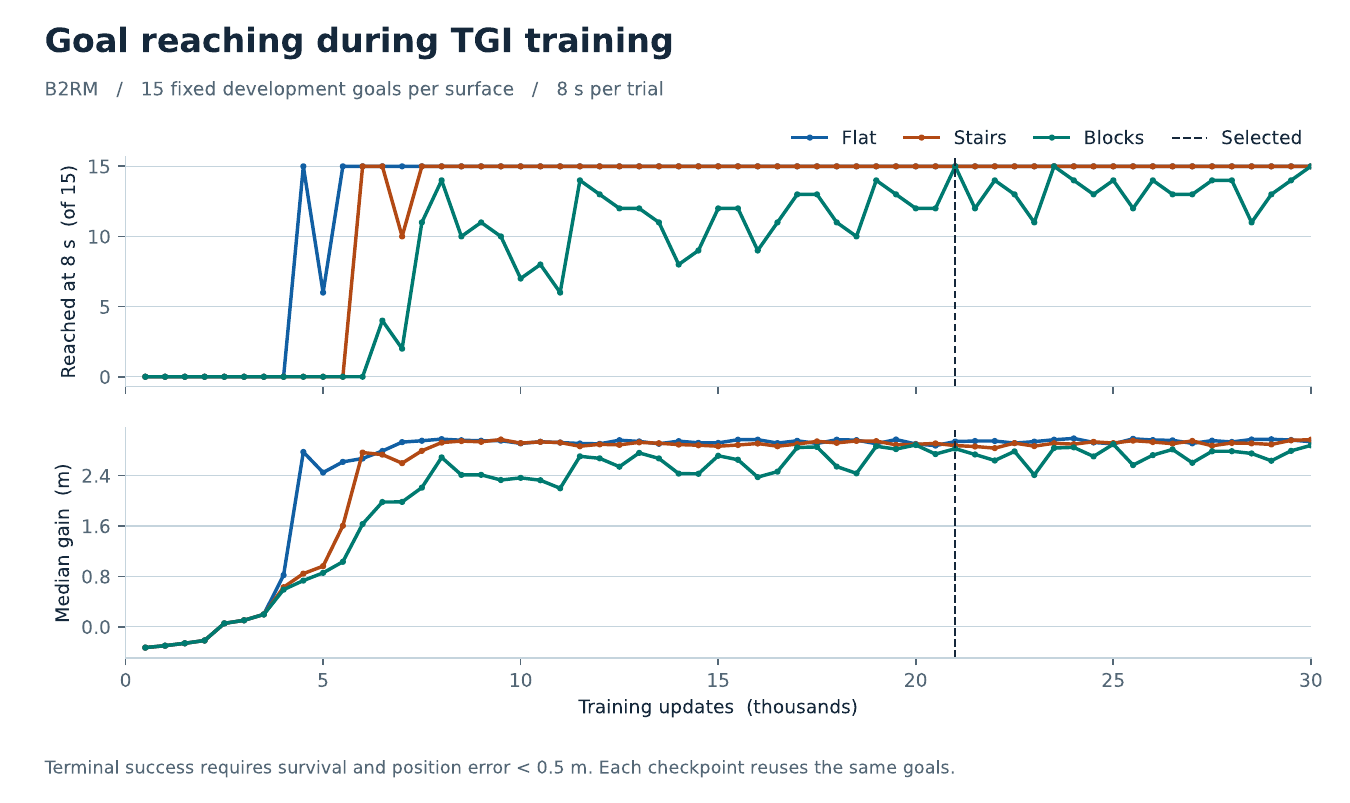}}\par
\smallnote{\textbf{Figure S4.} Training used 384 environments, seed 1758, 30,000 iterations and 28,824,576 simulated steps. Every 500 updates we tested 15 goals on each of three development terrains (flat, steps and blocks). The checkpoint at iteration 21,000 was the first to reach all 45 goals. Appendix P reports its local gate results.}

\page{P}{Local passage tests from matched starting states}
Each passage test begins with the recorded physical state and observation history at the handoff. On routes from S, the handoffs occur at the first control ticks with $x\geq3.22$ and $x\geq6.18$\,m. From B2, the test begins after standing up. Results are conditional on reaching these states.

\st{llrrrrrrr}
& & &\multicolumn{2}{c}{Our planner}&\multicolumn{2}{c}{FDM + MPPI}&\multicolumn{2}{c}{TGI}\\
Layout & Passage & Cut & Gain & End & Gain & End & Gain & End\\\hline
Nav & B1--C1 & 105.26 & 0.46 & P\,39.46 & 0.55 & F\,1.23 & 0.56 & F\,0.69 \\
Nav & C1--G & 150.08 & 0.71 & P\,31.05 & 1.11 & F\,2.53 & 2.35 & P\,1.97 \\
Nav & B2--C2 & 4.20 & 0.19 & P\,76.83 & 0.63 & F\,1.41 & 0.66 & F\,0.85 \\
Nav2 & B1--C1 & 112.52 & 0.33 & P\,42.71 & 0.85 & F\,1.87 & 0.91 & F\,1.00 \\
Nav2 & C1--G & 159.94 & 0.67 & P\,30.03 & 0.40 & F\,0.98 & 1.59 & F\,1.61 \\
Nav2 & B2--C2 & 4.20 & 0.03 & P\,69.01 & 0.50 & F\,1.15 & 0.33 & F\,0.56 \\
Nav3 & B1--C1 & 108.50 & 0.44 & P\,36.25 & 1.24 & F\,2.61 & 1.10 & F\,1.46 \\
Nav3 & C1--G & 149.72 & 0.54 & P\,34.31 & 1.59 & F\,3.53 & 1.70 & F\,1.62 \\
Nav3 & B2--C2 & 4.20 & 0.14 & P\,50.21 & 1.39 & F\,2.89 & 1.14 & F\,1.25 \\
\en
\smallnote{Cut is the handoff time in seconds. End gives the outcome (P for pass, F for failure) and elapsed seconds since handoff. Gain is the distance reduction in meters by eight seconds or an earlier stop. Every failure shown ended in contact with the protective floor.}

\head{Goals and shared trajectories}
Within 120\,s, the body must stay within 0.50\,m of the gate for 100 consecutive samples at 500\,Hz. TGI receives this local goal. FDM and our planner retain G. Our nine passages come from six full runs. FDM reuses its B2 starts and needs separate handoffs downstream. TGI starts separately at all nine handoffs. The 39 scores for full runs and passages draw on 27 distinct executions.

\head{Paired outcomes}
\st{lrrrrr}
Compared with our planner & Both pass & Ours only & Other only & Neither & Difference\\\hline
FDM + MPPI, arrival at G & 0 & 6 & 0 & 0 & $+100.0$ pp\\
FDM + MPPI, local gate & 0 & 9 & 0 & 0 & $+100.0$ pp\\
TGI, local gate & 1 & 8 & 0 & 0 & $+88.9$ pp\\
\en
We subtract the comparator's pass rate from ours and report the difference in percentage points (pp). Summing rows would count some runs twice.

\head{Early progress and successful passage}
On Nav from C1 to G, TGI passed the gate in 1.97\,s and our planner took 31.05\,s. Across all nine passages, median early gains were 0.439\,m for our planner, 0.851\,m for FDM and 1.100\,m for TGI. A robot can move quickly toward a gate before falling. Passing requires it to stay near the gate.

\page{Q}{Using TACOS to select a foot and a target}
\head{A shared foothold-tracking controller}
We adapted the released TACOS RGB model of Fortin et al.~\citep{tacos} (revision \fn{da3bcd52}, checkpoint \fn{day1_h2_s0}) to the same command interface as Predicted. The adapter fuses image costs on a 4\,cm grid. For a candidate at $p$, it combines the highest RGB cost under the sole footprint $A(p)$ with the squared horizontal distance from the nominal target $p_0$.
\[
 C(p)=\max_{s\in A(p)} R_{\mathrm{RGB}}(s)
          +4\,\mathrm{m}^{-2}\|p-p_0\|_{xy}^{2}.
\]
The adapter chooses a leg by remaining forward reach, breaks ties in the order FL, FR, RL, RR and avoids consecutive steps by the same leg when possible. It considers reachable, observed targets nearby. TACOS and Predicted share the tracking controller and joint guard. They differ in visual input, leg order, observation history and candidate generation.

\par\noindent\makebox[\linewidth][c]{\includegraphics[width=.95\linewidth]{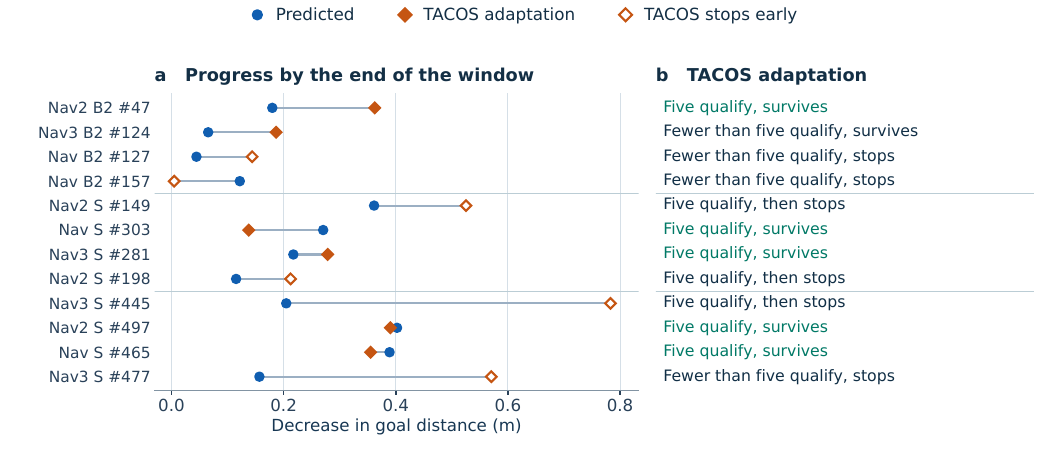}}\par
\smallnote{\textbf{Figure S5.} Each pair starts from the same state. The change in distance to G includes motion before a stop. On Nav3 at command 445, the TACOS adapter advances farther and completes five qualified landings, then stops before the five-second window ends.}

\head{What separates a successful first step from continued walking?}
The first leg or target differed between TACOS and Predicted in every pair. Comparing TACOS with its own geometric alternative changed 37 of 106 actions within the scoring windows. We excluded a record at 5.08\,s for command 281. The RGB model influenced decisions, but several other differences also enter the comparison with Predicted.

TACOS loaded the intended face on 11/12 first commands and passed 5/12 full windows. At starts 127, 157 and 477 it stopped before issuing four commands. At 124 it issued only three by the cutoff. At 149, 198 and 445 it completed five qualified landings before a later failure within the window.

\page{R}{Eight withdrawals during full navigation}
\head{From first load to the first command for another leg}
Five yielding runs in Appendix N include eight withdrawals, all by the right front foot (FR). We reconstructed their timing from 500\,Hz force and position logs, planner events and issued commands. The two H0 runs share the approach to the panel.

\st{llrrrrrrrl}
Start & Site & ID & Load (s) & Flag & Return cmd. & Stable & Resumption & Next & Leg / ID\\\hline
Nav B2 & H1 & 6 & 8.056 & 44 & 44 & 334 & 364 & 524 & FL / 8\\
Nav B2 & H2 & 62 & 28.354 & 86 & 166 & 396 & 446 & 446 & RL / 64\\
Nav2 S & H0 & 45 & 21.420 & 40 & 320 & 548 & 600 & 840 & FL / 48\\
Nav2 B2 & H1 & 8 & 8.716 & 64 & 184 & 384 & 444 & 4,524 & FL / 10\\
Nav2 B2 & H2 & 56 & 35.776 & 64 & 164 & 754 & 1,004 & 1,004 & RL / 58\\
Nav3 S & H0 & 45 & 21.420 & 40 & 320 & 548 & 600 & 840 & FL / 48\\
Nav3 B2 & H1 & 8 & 8.826 & 54 & 274 & 360 & 494 & 954 & FL / 11\\
Nav3 B2 & H2 & 41 & 20.634 & 106 & 126 & 438 & 486 & 486 & RL / 43\\
\en
\smallnote{Load gives absolute simulation time. The next five columns give milliseconds since first load. Flag marks exclusion of the failed site. Return cmd.\ marks the time the planner issued a separate command for the return site. Stable marks completion of the first 0.20\,s of stable support. Resumption marks the restart of forward planning. Next marks the first command to another leg. Appendix W gives its completion time. Command IDs are local to each run.}

\head{Why can the foot land before the return command?}
In seven withdrawals, guidance began at the alarm, before the separate return command. At H1 on Nav from B2, the two coincided.

In Figure~\ref{fig:lead} (Nav3, B2, H1), guidance toward the stored site began at 54\,ms during command 8. The foot loaded firm ground at 160\,ms. The plot ends at 240\,ms. Command 9 specified the same site at 274\,ms, 114\,ms after contact. The foot met the physical support criterion at 360\,ms. The planner resumed forward planning at 494\,ms.

\head{What the simulator measured and the planner estimated}
\st{llrrrrr}
Start & Site & Peak sink & Min force (N) & Physical span & Estimated span & Site error\\\hline
Nav B2 & H1 & 6.244 & 155.014 & 1.418 & 1.130 & 27.321\\
Nav B2 & H2 & 17.357 & 69.120 & 1.877 & 1.886 & 17.816\\
Nav2 S & H0 & 76.861 & 91.203 & 1.400 & 1.530 & 22.703\\
Nav2 B2 & H1 & 16.551 & 131.132 & 4.662 & 1.096 & 14.822\\
Nav2 B2 & H2 & 35.465 & 39.921 & 1.552 & 2.710 & 26.597\\
Nav3 S & H0 & 76.861 & 91.203 & 1.400 & 1.530 & 22.703\\
Nav3 B2 & H1 & 15.003 & 137.866 & 1.897 & 1.969 & 14.963\\
Nav3 B2 & H2 & 20.950 & 80.755 & 4.617 & 1.716 & 12.177\\
\en
\smallnote{Distances are in mm. Peak sink is the greatest downward travel of the panel in that run. Minimum force and physical position span refer to the first continuous 0.20\,s of stable support on a different surface. The planner records estimated position span and site error when it checks whether forward planning can resume.}

\head{How long did the next leg wait?}
At H1 on Nav2 from B2, the robot regained stable support at 384\,ms and forward planning resumed at 444\,ms. Another leg received a command at 4.524\,s and completed the support transfer at 4.784\,s. At H2 in that run, the planner commanded another leg as soon as forward planning resumed. In the six near-rigid runs, peak panel travel was at most 0.0283\,mm. None triggered a failed-site exclusion or return. The unnecessary return in Appendix H occurred with a different planner configuration.

\page{S}{Early replanning from prediction error and computation time}
\head{Both runs with an extra trigger stopped before reaching G}
Both variants retained contact recovery (see also Appendix M.1). One could also revise a pending command ahead of schedule if the error in predicted body translation at the tenth 50\,Hz tick exceeded a fixed threshold (38.139\,mm, rounded). The error is the Euclidean norm of the difference between estimated and predicted translation. The trigger uses translation alone. The test leaves open whether combining translation, orientation and touchdown errors would help.

Among 2,346 commands in the six earlier runs of Appendix K, 125 had a pending command in the relevant window. All occurred in two runs from B2. With scheduled replanning, 65 windows supplied an eligible signal and 17 exceeded the threshold. Changing the first decision alters subsequent observations, so only two trajectories offer a matched comparison.

\st{lrr}
Observed quantity & Nav B2 & Nav2 B2\\\hline
Waiting commands / eligible signals / exceedances & 52 / 24 / 7 & 73 / 41 / 10\\
First affected command & 254 & 138\\
Observed residual (mm) & 38.76 & 43.80\\
Residual available (simulation s) & 97.18 & 64.40\\
Early / scheduled issue (simulation s) & 97.28 / 97.38 & 64.48 / 64.54\\
Lead (simulation ms) & 100 & 60\\
Replanning / time to write (wall s) & 6.960 / 7.189 & 4.309 / 4.529\\
Later rejected jump (rad) & 0.6347 & 0.6688\\
Stop time with revision (simulation s) & 103.38 & 67.86\\
Scheduled replanning & Goal & Goal\\
\en
The trigger advanced the next command by 100\,ms on Nav and 60\,ms on Nav2. It also changed FR to FL on Nav and moved the FR target on Nav2. Both revised runs later stopped at the joint guard. Both runs with scheduled replanning reached G. Because the commands changed along with their timing, this result concerns the combined revision rule.

\head{Time to issue a command in the final runs}
Each of the 4,986 commands in Appendix N matched one controller update. We measured wall time from observation capture to output write for that update. This includes physical previews, selection, validation and writing the command.

\st{lrrrr}
Surface & Commands & Median (ms) & 95th percentile (ms) & Above 20\,ms\\\hline
Yielding & 2,423 & 664.04 & 4,635.92 & 2,421\\
Near-rigid & 2,563 & 557.35 & 2,264.85 & 2,563\\
\en
These times cover only updates that issued a command. They cover more than neural network inference and exclude low-level updates that sent no new command. Across the twelve runs, elapsed wall time was 3.3 to 9.8 times simulated time. The simulator can pause during planning. A lead of 60 or 100\,ms in simulation therefore gives no assurance that an asynchronous controller could send the command in time.

\page{T}{Walking faster along previously optimized routes}
\head{A separate experiment with a fixed tracking controller}
We used trajectories from six known routes to shorten simulated traversal time on those same routes. The robot and contact controller stayed fixed. This experiment is separate from the full runs in Appendix N.

The faster policy (V3) begins with an earlier navigation planner (K300). It can switch once all feet have advanced beyond an initial stance length and no command or recovery needs attention. The new selector ranks candidate outcomes using learned support progression, depth, proprioception and memory. It can expand the candidate set or wait. It retains only part of the earlier recovery logic.

\st{lrrrrrr}
Start & K300 (s)& V3 (s)& Saving (s)& Switch (s)& Queries & Issues\\\hline
Nav S & 188.052 & 154.948 & 33.104 & 23.04 & 474 & 485\\
Nav2 S & 194.726 & 162.302 & 32.424 & 24.08 & 705 & 514\\
Nav3 S & 192.238 & 155.048 & 37.190 & 24.08 & 540 & 480\\
Nav B2 & 116.650 & 91.510 & 25.140 & 36.48 & 196 & 262\\
Nav2 B2 & 99.846 & 91.254 & 8.592 & 42.60 & 215 & 226\\
Nav3 B2 & 93.782 & 83.644 & 10.138 & 27.36 & 267 & 238\\\hline
Total & 885.294 & 738.706 & 146.588 & --- & 2,397 & 2,205\\
\en
\smallnote{Both columns use the 250-sample arrival rule. Requiring 251 samples (0.500\,s) adds 0.002\,s to each time. The first selector query follows the switch by one control tick. Total simulated traversal time fell by $1-738.706/885.294=16.56\%$.}

\head{Which choices had the selector seen during training?}
Offline search simulated alternative continuations from intermediate states. The six routes supplied 1,961 candidate sets with 111,298 raw entries. Counting an expanded search separately gives 2,397 queries in the V3 runs. Grouping by observation digest and expansion status leaves 2,374 unique records. In every record, the candidate digest, expansion flag and selected option match a training example. The selector generated candidates online, yet all scored choices had already appeared in training.

\head{When did the withdrawals occur?}
Body, foot, force and panel traces match within each pair before the switch. In all eight withdrawals, forward planning resumed during this shared phase. The latest resumption was at 22.02\,s (H0 on Nav2 and Nav3). The switch occurred at 24.08\,s. The faster phase therefore supplies no additional recovery test.

These savings describe motion on familiar routes. Computation speed and performance on new states remain separate questions. The K300 and V3 runs contribute no additional trials to Appendix N.

\page{U}{Which results share an implementation?}
\head{What each comparison holds fixed}
\st{>{\raggedright\arraybackslash}p{.208\linewidth}>{\raggedright\arraybackslash}p{.305\linewidth}>{\raggedright\arraybackslash}p{.42\linewidth}}
Question & Matched conditions & Scope\\\hline
Timing (G) & Eight paired events and six paired routes. & Same planner and detector. We vary response timing at one alarm or apply each schedule throughout the route.\\
Earlier tests (G.1, H) & Two sites and three responses. & Off affected timing even without an alarm. H documents two reruns.\\
Withdrawal (I) & One H1 encounter per layout. & Load-qualified and Position only agree. A separate H2 test compares ways to choose among qualified sites.\\
Retreat (J) & One shared outward path on each of three layouts. & Both stored contacts and coordinates can change. The return planner stays fixed within a layout.\\
Forward steps (K--M) & Twelve states from six earlier runs. & Predicted, Geometric and Reduced state share a revision, controller and joint guard. Geometric retains physical previews.\\
Navigation (N, R) & Six starts under two panel conditions. & One planner across all twelve runs. Five pairs encounter a designated panel.\\
Adaptations (O--Q) & Six starts for FDM, nine gates for FDM and TGI, twelve states for TACOS. & Starting conditions match within each test. Training, sensing, control authority and computation vary by system.\\
Other tests & See J.1 for memory and M.1 for forecasts. & S and M.1 test early revision separately from support alarms.\\
Cadence (T) & Six optimized routes. & All scored choices appear in training. The outcome is simulated travel time.\\
\en

\head{Why local pass counts differ across versions}
K300 reached G from all six yielding starts and passed seven of nine local gates. On Nav2 and Nav3 from B2, the robot touched C2 but did not keep its body near the gate long enough. After revisions to support transitions, contact checks and previews, the final planner passed all nine gates. Several changes could explain the two extra passes. We retained the original FDM and TGI runs after verifying that their starts matched the corresponding yielding passages.

\head{When did four-step predictions affect commands?}
The final policy and controller digests begin with \fn{796b0fd0} and \fn{656cd044}. The forward test adjusts the ranking with $J_4$ (Appendix D). In full navigation, the planner ranks by $S_1$ and checks execution. It computed 507 complete $J_4$ scores on copies across 2,484 recorded candidate lists. These scores served only for analysis. A separate four-step check weighs supported progress against poor support margins, return reach and target error. Among 4,986 issued commands, we identified one explicit change of internal choice on Nav3 from S (command 265 at 96.94\,s). The issued command differed from that internal choice. Its effect on arrival is unknown.

\head{Analysis and manuscript preparation}
We reconstructed arrival, first load, stable support, subsequent steps and command timing from archived runs. Model errors come from saved validation summaries. OpenAI Codex, a generative AI assistant, helped draft and edit the manuscript and write offline analysis and plotting scripts. Simulations and recorded controller outputs supply the data.

\page{V}{Replacing the short-term body forecast}
\head{A substitution throughout each run}
We replaced five outputs of the one-step predictor in the earlier navigation planner. At every prediction, the substitute set body translation to one quarter of the proposed foot displacement and kept roll and pitch at their current values. This rule also applied during recovery. Foot and contact predictions, current body state, the four-step model, memory and physical previews remained available.

\st{lrrrrl}
Start & First change (s) & Calls & Original G (s) & Substitute stop (s) & Reason\\\hline
Nav S & 8.32 & 214 & 188.052 & 36.480 & Joint guard\\
Nav B2 & 7.98 & 17 & 116.650 & 150.000 & Timeout\\
Nav2 S & 8.32 & 145 & 194.726 & 25.660 & Joint guard\\
Nav2 B2 & 8.30 & 43 & 99.846 & 13.880 & Localization lost\\
Nav3 S & 8.32 & 98 & 192.238 & 240.000 & Timeout\\
Nav3 B2 & 8.04 & 18 & 93.782 & 9.060 & Joint guard\\
\en
\smallnote{First change marks the earliest difference in joint targets. The Calls column gives the number of substitutions. Original G gives arrival under the 250-sample rule. Substitute stop gives the termination time for each paired run.}

\head{Why this result can coexist with strong geometric ranking}
The substitution changed the five outputs at every recorded intervention. The original planner reached G from all six starts. With substitution, three runs stopped at the joint guard, two timed out and one lost localization. This earlier planner depended on its body forecasts. Repeated substitutions can alter candidate checks, recovery decisions and the observations available at every later step.

Appendix L changes how candidates are ranked over a short window. Geometric and Predicted both produced five qualified landings at each start. Here, the intervention changed the values available to the planner throughout a route. Neither comparison isolates the benefit of adding a body forecast to an equally tuned foot predictor.

\head{Two additional traversals}
An earlier controller evaluation used a separate 7\,m simulated course with the destination at $(6.25,0)$\,m. Under the 251-sample rule, the robot arrived at 87.490\,s in the forward arrangement and 74.800\,s in the reversed arrangement. In the forward run, command 112 for the left front foot triggered an unnecessary withdrawal on a rigid surface. These runs have no matched external comparator. Reversing the course layout tests a different task from walking backward over a previously traveled path in Appendix J.

\page{W}{Return-site selection and support transfer}
\head{Choosing where to withdraw on the way from B2 to G}
The five policies below start at B2 and must reach G. This comparison includes the H2 case in Appendix I. In Appendix J the goal changes at C2 and the robot must walk backward to B2. Those return trips are a separate experiment. In the first two rows, a raw sample is replaced by the retained center only if the timestamp identifies a unique center within 25\,mm and that center still passes the geometric checks. Otherwise the raw position is used.

\st{p{.23\linewidth}p{.42\linewidth}ccc}
Policy & How the return site is chosen & Nav & Nav2 & Nav3\\\hline
Several sites & Rank load-qualified sites and keep the stored center when possible. & Pass & Pass & Pass\\
Most recent & Take the latest reachable qualified site under the same centering rule. & Pass & Timeout & Pass\\
Raw coordinates & Rank load-qualified sites at their raw coordinates. & Lost & Timeout & Guard\\
Position only & Use the same raw coordinates without the load requirement. & Lost & Timeout & Guard\\
Depth & Propose a target from registered depth. & Veto & Lost & Failure\\
\en
\smallnote{Lost indicates a perception or localization stop. Guard means the joint guard rejected a command. Veto means no return was admitted. Failure denotes physical termination.}

Both raw-coordinate policies issued identical commands within each layout (16, 9 and 42 commands, respectively). Neither reached G. The first row also changes how sites are located, so its advantage cannot be assigned to load screening alone. In an offline check, retrieval with and without load screening agreed in seven of eight encounters. The remaining targets differed by 4.10\,mm. We did not execute the alternative target in that check.

\head{Which steps followed the eight withdrawals in the final runs?}
For the events in Appendix R, \emph{Completion} gives the time of the first support transfer after forward planning resumes, when another leg completes a step with sustained load near its target. \emph{Since load} measures elapsed time from first panel load. The last columns cover the four commands immediately after the return command, including same-foot adjustments. Each digit scores one command. \emph{Loaded} requires completion, valid touchdown and 40\,ms of loading near the target before completion. \emph{Qualified} also requires touchdown within 32\,mm ($Q=1$).

\st{llrrrcc}
Start & Panel & Next leg & Completion (s) & Since load (s) & Loaded & Qualified\\\hline
Nav B2 & H1 & FL & 8.780 & 0.724 & \fn{1111} & \fn{1111}\\
Nav B2 & H2 & RL & 29.020 & 0.666 & \fn{1111} & \fn{1111}\\
Nav2 S & H0 & FL & 22.440 & 1.020 & \fn{1111} & \fn{1111}\\
Nav2 B2 & H1 & FL & 13.500 & 4.784 & \fn{1101} & \fn{1101}\\
Nav2 B2 & H2 & RL & 37.020 & 1.244 & \fn{1111} & \fn{0000}\\
Nav3 S & H0 & FL & 22.440 & 1.020 & \fn{1111} & \fn{1111}\\
Nav3 B2 & H1 & FL & 10.060 & 1.234 & \fn{1111} & \fn{0011}\\
Nav3 B2 & H2 & RL & 21.320 & 0.686 & \fn{1111} & \fn{1111}\\
\en
All eight withdrawals led to a support transfer. Of 32 commands, 31 met the loading criterion and 25 met $Q$. Five sequences had four qualified landings. At H2 on Nav2 from B2 the first-touch errors were 94.3, 37.9, 84.6 and 105.4\,mm. All four commands resulted in sustained load near the target.

\page{X}{Reading the contact traces and videos}
\projectlink\par The three-response videos use the earlier planner (Appendix G.1). Figure~\ref{fig:lead} shows two responses with the navigation planner. Appendix R gives the withdrawal timeline. Appendix Z compares the observation windows.

\head{Events to look for}
\st{lp{.66\linewidth}}
Example & What to check\\\hline
Nav3, H1 & Compare the first dip in force with the later instant when the joint targets for Immediate and Off first differ.\\
Nav2, H0 & The shared observation interval is short. The joint guard stops both Step-end and Off.\\
Near-rigid Nav3, H1 & The designated contact triggers no alarm. An unnecessary intervention occurs on a later command.\\
Nav2, B2 to G & At H2, distinguish the first load on a new surface, stable support and resumption of forward planning.\\
B2 to C2 and back & The outward path is shared. Measure time from the goal change and watch when foot placements begin to differ.\\
Nav, B2, command 127 & Count distinct legs as well as qualified landings. The same foot can move several times.\\
\en

\head{Why the video and matched comparison give different durations}
The video counts time under load from first panel load until each response stops or reaches 10\,s. Appendix G.1 starts counting just after the first difference in joint targets and stops all three counts at the earliest endpoint. The difference matters most when one response keeps loading the panel after another stops.

\st{llrrr}
Site & Loading interval & Immediate (ms) & Step-end (ms) & Off (ms)\\\hline
Nav2 H0 & First load to individual cutoff & 10 & 22 & 22\\
        & Joint target divergence to common cutoff & 0 & 12 & 12\\
Nav3 H1 & First load to individual cutoff & 42 & 9,510 & 1,374\\
        & Joint target divergence to common cutoff & 8 & 3,870 & 1,340\\
\en
At H1 all responses share 34\,ms of loading through the first difference in joint targets. Step-end accumulates 3,870\,ms in the matched interval and 5,606\,ms after the earliest stop. The video thus reports $34+3,870+5,606=9,510$\,ms. We exclude any frames rendered after a response reaches its own terminal event.

\head{Where commands fail the landing test}
With the initial registration held fixed, 1,005 of 2,423 commands on yielding terrain and 1,163 of 2,563 on near-rigid terrain meet $Q$. Among completed commands with valid touchdown, first-touch error exceeds 32\,mm in 1,351 and 1,285 cases, respectively. Another 26 and 20 commands touch down within tolerance but lack the required loading duration. The totals include adjustments and can include early recontacts. Appendix Y separates the registration offset from local execution error.

\head{What the video can resolve}
A 4\,ms change spans two physics intervals at 500\,Hz. At 25 frames per second, successive frames are 40\,ms apart. Use the force trace to identify the brief initial loss of load and the video to follow the subsequent changes in posture and foot position.

\page{Y}{What does the first-touch error measure?}
All six runs from S reached G, yet none of the 1,659 commands in their second halves met $Q$. We reconstructed each command from its issue time, foot, completion record and physical contacts.

\head{Two ways to locate the same target}
Scoring fixes the translation $s_0$ from odometry to world coordinates at 4.2\,s. Let $p_L$ be the commanded target and $x$ the physical sole position at touchdown. At command issue, $b_L$ and $b_W$ are the estimated and true body positions. The frames share the measured orientation. The original target $p_0$ and a target aligned at issue $p_\ast$ give
\[
 p_0=p_L+s_0,\quad p_\ast=p_L+b_W-b_L,\qquad
 x-p_0=\underbrace{(x-p_\ast)}_{\text{local execution error}}+
       \underbrace{(p_\ast-p_0)}_{\text{registration offset}}.
\]
The vectors add, but their lengths generally do not. We used simulator truth at issue to compute $p_\ast$ offline, without using the landing. Earlier map or memory errors remain.

\par\noindent\makebox[\linewidth][c]{\includegraphics[width=.94\linewidth]{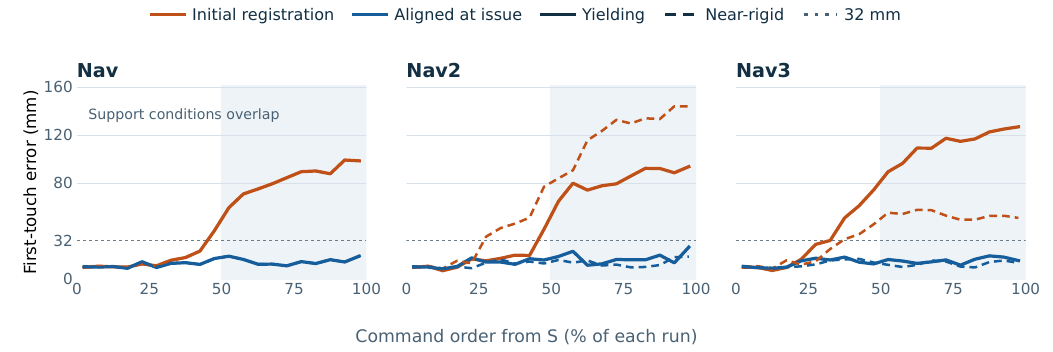}}\par
\smallnote{Each point is the median over observed touchdowns in one twentieth of a run. Shading starts after $\lfloor N/2\rfloor$ commands. The two conditions overlap on Nav. The dotted line marks the 32\,mm tolerance.}

\st{lrrrrr}
Condition & Issued & Touchdowns & Median / 90th, fixed & Median / 90th, at issue & Passes, fixed / at issue\\\hline
S first half & 1,656 & 1,637 & 15.85 / 50.19 & 12.05 / 23.55 & 1,221 / 1,592\\
S second half & 1,659 & 1,644 & 88.73 / 131.77 & 14.27 / 28.48 & 0 / 1,531\\
B2 first half & 833 & 808 & 21.21 / 45.90 & 14.22 / 33.03 & 592 / 716\\
B2 second half & 838 & 788 & 33.24 / 55.29 & 12.88 / 28.20 & 355 / 735\\\hline
All commands & 4,986 & 4,877 & 36.61 / 108.76 & 13.17 / 27.21 & 2,168 / 4,574\\
\en
\smallnote{Errors (mm) use observed touchdowns up to completion or the next command. Pass counts include all commands and test for three consecutive 50\,Hz samples over the remaining command interval. Only the fixed frame defines full-run $Q$. The second count is an offline diagnostic.}

From S, the median offset grew from 10.86 to 91.22\,mm between halves. Across the six yielding B1--C1 and C1--G passages, 579 of 580 commands completed. None passed $Q$, while 533 passed after alignment. These passages overlap the intervals above. Terrain and stance also change with time.

\head{Why the short forward test differs}
All four methods translate controller coordinates and anchors once at each of 12 earlier starts. The shift (13.66 to 128.89\,mm) combines estimated rolling contact with a development correction of $(-1.6,-1.6,1.0)$\,mm per meter traveled. The map, exclusions and stored sites persist. With the shift included in scoring, Predicted and Geometric each qualify 60/60 commands. Scoring the same contacts against the untranslated map gives 26 and 24 passes, respectively. This rescoring leaves the executed motion unchanged.

\page{Z}{Contact timing, recontacts and continued walking}
\head{A brief dip in force can precede sustained unloading}
In both earlier three-way tests the right front foot force on the failing panel first fell to at most 1\,N before the joint targets differed. \emph{First dip} gives the time of that sample. \emph{Start} marks the first of 11 consecutive samples at or below 1\,N (20\,ms). Both times are relative to first load. The last three columns measure cumulative loading and impulse after the first difference in joint targets, with 2\,ms per sample.

\st{llrrrrr}
Panel & Response & First dip (ms) & Start (ms) & $>1$\,N (ms) & $>10$\,N (ms) & Impulse (N\,s)\\\hline
H0 & Immediate & 8 & 12 & 0 & 0 & 0.00\\
 & Step-end & 8 & 12 & 12 & 12 & 0.58\\
 & Off & 8 & 12 & 12 & 12 & 0.58\\\hline
H1 & Immediate & 4 & 64 & 8 & 6 & 0.34\\
 & Step-end & 4 & 144 & 3,870 & 3,868 & 665.61\\
 & Off & 4 & 144 & 1,340 & 1,338 & 304.58\\
\en
The common intervals are $(40,640]$\,ms at H0 and $(54,4394]$\,ms at H1. We score continued walking separately over ten seconds. At H0 the joint guard stopped Step-end and Off. At H1 Step-end repeatedly loaded the panel without a support transfer. Only Immediate passed both tests. The large difference in loading duration occurred at H1.

\head{Which comparisons carry over to the final planner?}
Immediate reproduced both return targets and event times with the navigation planner. The two-schedule test (Appendix G) measures all eight events. At H1 on Nav3 its common interval extends to 10\,s, yielding 8 and 9,476\,ms. Restricting both new traces to the earlier interval gives 8 and 3,870\,ms. Only the earlier protocol includes Off.

\head{A support transfer can succeed after an off-target touchdown}
On Nav2 from B2, the right front foot loaded H2 at 35.776\,s. Command 57 withdrew it. The robot regained stable support at 36.530\,s and forward planning resumed at 36.780\,s. All four subsequent commands sustained load near the target, yet all four missed the touchdown tolerance.

\st{llrrrrr}
Command & Foot & Unload (ms) & Touchdown (s) & Fixed (mm) & At issue (mm) & Completion (s)\\\hline
58 & RL & 2 & 36.822 & 94.34 & 71.06 & 37.020\\
59 & RR & 70 & 37.178 & 37.93 & 25.73 & 37.460\\
60 & RL & 24 & 37.656 & 84.64 & 67.12 & 37.820\\
61 & FL & 2 & 37.918 & 105.37 & 83.55 & 38.160\\
\en
On command 58 the foot touched the old platform again after one low-force sample. Following at least 20\,ms of unloading, it contacted the target stone at 36.910\,s (24.67\,mm fixed error, 4.23\,mm aligned). We retain the original touchdown. On command 60 the error remained 67.12\,mm after alignment. Of 4,877 observed touchdowns, 162 followed less than 20\,ms of unloading.

\head{Two steps on Nav from S}
The first step on the start pad had 15.41\,mm fixed and 15.36\,mm local error. On the beams, command 380 had an 86.46\,mm offset at issue. The left rear foot touched down at 128.486\,s with 80.91\,mm fixed and 19.87\,mm local error. The step ended at 128.600\,s. The robot passed the C1 gate at 144.718\,s and reached G at 188.054\,s.

\end{document}